\documentclass[11pt]{article}
\usepackage[margin=1in]{geometry}
\usepackage[T1]{fontenc}

\usepackage{natbib}
\usepackage{microtype}
\usepackage{amsmath,amssymb,amsthm,mathtools}
\usepackage{booktabs,tabularx,array}
\usepackage{graphicx}
\usepackage{subcaption}
\usepackage{tikz}
\usetikzlibrary{arrows.meta,positioning}
\usepackage{float}
\usepackage{placeins}
\usepackage{enumitem}
\usepackage{xcolor}
\usepackage{url}
\usepackage{needspace}
\usepackage{hyperref}
\usepackage{bookmark}
\usepackage[capitalise,nameinlink,noabbrev]{cleveref}
\definecolor{routeblue}{HTML}{245B8F}
\definecolor{routebluefill}{HTML}{EEF5FB}
\definecolor{callorange}{HTML}{D9772A}
\definecolor{callorangefill}{HTML}{FFF4E8}
\definecolor{postred}{HTML}{B94C43}
\definecolor{postredfill}{HTML}{FCEFED}
\hypersetup{
  pdfauthor={Viet Vu, Lihua Lei, Zhenyu Zhao, Xiaoman Luo, Sui Huang},
  hidelinks,
  breaklinks=true,
  bookmarksopen=true,
  bookmarksnumbered=true
}

\graphicspath{{arxiv/}{figures/}}

\newcounter{methodstep}
\newcounter{proofstep}[subsection]
\newcommand{\proofstepheading}[1]{%
  \par\medskip
  \stepcounter{proofstep}%
  \noindent\textbf{Step \theproofstep: #1}\enspace\ignorespaces}

\newtheorem{theorem}{Theorem}

\newtheorem{lemma}{Lemma}

\theoremstyle{definition}

\theoremstyle{plain}
\newtheorem{assumption}{Assumption}
\newtheoremstyle{boldremark}
  {3pt}{3pt}{\normalfont}{}{\bfseries}{.}{.5em}{}
\theoremstyle{boldremark}

\theoremstyle{plain}

\floatstyle{ruled}
\newfloat{algorithm}{tbp}{loa}
\floatname{algorithm}{Algorithm}
\crefname{algorithm}{Algorithm}{Algorithms}
\Crefname{algorithm}{Algorithm}{Algorithms}
\crefname{assumption}{Assumption}{Assumptions}
\Crefname{assumption}{Assumption}{Assumptions}
\crefname{appendix}{Appendix}{Appendices}
\Crefname{appendix}{Appendix}{Appendices}

\newcommand{\E}{\mathbb E}
\newcommand{\Pp}{\mathbb P}
\newcommand{\ind}{\mathbf 1}
\newcommand{\A}{\mathcal A}

\newcommand{\TP}{\mathrm{TP}}
\newcommand{\FP}{\mathrm{FP}}
\newcommand{\FN}{\mathrm{FN}}
\newcommand{\TN}{\mathrm{TN}}

\title{Recalibrated Routing for LLM Judges: \\Optimizing Classification Metrics On A Budget}
\author{%
  Viet Vu$^{1}$, Lihua Lei$^{1}$, Zhenyu Zhao$^{2}$, Xiaoman Luo$^{3}$, Sui Huang$^{4}$\\[5pt]
  \normalsize $^{1}$Stanford University \quad $^{2}$Google DeepMind \quad
  $^{3}$Roblox \quad $^{4}$Databricks%
}

\date{}

\begin{document}
\maketitle

\begin{abstract}
Routing is important in LLM-as-a-judge research because it combines models
with different comparative strengths in a cost-effective manner. In practice, performance of such routers is often measured using interpretable classification metrics such as precision, recall, and $F_1$ score; however, existing methods typically optimize objectives in the form of average proxy quality that need not align with these deployment metrics. In this paper, we develop ReCal-Route, a budget-aware framework that directly optimizes the user-specified classification metric. In particular, we use a quasi-linear representation to formulate routing as a mixed-integer linear program with nuisance parameters. Furthermore, we introduce a post-call recalibration that uses the returned prediction to further improve decisions without additional model calls. For theoretical guarantees, we derive regret bounds in terms of probability and cutoff estimation error.
We apply the method to a real-world safety violation detection problem at a tech company and find that ReCal-Route improves upon the competing methods in $F_1$.
\end{abstract}

\section{Introduction}
\label{sec:introduction}

LLM-as-a-judge research is important in areas such as content moderation,
where large volumes of items must be evaluated quickly. There is much heterogeneity between LLM judges in three main dimensions: (i) inference costs at scale, (ii) reasoning capabilities, and (iii) alignment with human assessment - this is due to AI models behaving differently, thus leading to either overaggressive flagging policies or conservative flagging even between models with similar reasoning capabilities. This gives
a routing problem: using information available before any call, which
judge should assess an item, and should a second judge be consulted?
The goal is to improve classification performance within a budget.

While the routing perspective is not new
\citep[e.g.,][]{chen2024frugalgpt,hu2024routerbench,ong2025routellm,dekoninck2025unified,zhang2025avengers,li2026wiserouter},
we identify two major limitations. First, existing methods largely optimize
average per-query quality, for example by minimizing 0--1 loss or
maximizing a proxy quality score. These objectives often fail to incorporate differences between false negative and false positives, as well as common classification metrics such as precision, recall and $F_{1}$ that are often used and reported in practice. Moreover, from a mathematical perspective, precision and $F_1$
are nonlinear functions of aggregate classification rates and generally
cannot be generally written as averages or expectations of fixed per-query scores
\citep[e.g.,][]{koyejo2014generalized,parambath2014fmeasure,kotlowski2016surrogate}.
This misalignment matters for safety screening in content moderation,
where most content is safe (negative label) and high accuracy can coexist with a high
false-negative rate and poor detection of violations. Conversely,
excessive false positives may discourage content producers and reduce
the production or utilization of legitimate content. We therefore optimize the
classification metric directly. In this work we primarily focus on $F_{\beta}$, as this family of classification metrics balances nicely between precision and recall depending on practitioner needs.

Second, using the selected judge's raw label can discard information
returned by the LLM. For example, it is common to ask LLMs to return a
confidence score along with the answer. Confidence scores need not be calibrated probabilities
\citep{guo2017calibration,groot2024overconfidence}, but they may still contain information about the
true label. In addition, pre-call context, such as content type or source,
may be associated with how conservative an LLM's judgments are.
Instead of using the selected judge's raw label as the final decision, we
add a post-routing layer that recalibrates the LLM judgment by training a
simple prediction model for the ground-truth label using the LLM label,
pre-call context, confidence scores, and any other auxiliary information
available after the LLM call. Its decision class includes the common practical rule of using only the LLM's raw label. Thus, at the population optimum, recalibration never hurts the
final performance and can strictly improve upon the uncalibrated version
when the raw labels yield suboptimal decisions for the deployment metric.
This is analogous to the no-harm calibration in the causal
inference literature
\citep{lei2021regression,cohen2024noharm}
and the survey literature
\citep{cassel1976generalized,sinai2026predictive}.
The idea of improving raw LLM outputs through another model has been
applied to aggregate decisions from a panel of judges
\citep[e.g.,][]{zhu2026stopping}. Here, we show that it is advantageous
even for a single judge.

\paragraph{Contributions.}
\textbf{(i) Framework:}
We formulate recalibrated routing for LLM judges on a budget as a
constrained nonlinear policy learning problem \citep{athey2021policy}. We use classification
metrics as objectives and focus on $F_\beta$, a generalization of the
$F_1$ score.
\textbf{(ii) Method:}
We propose ReCal-Route, a two-stage procedure using a static dataset of
contexts, ground-truth labels, and candidate judges' evaluations. First,
we cross-fit conditional label probabilities using context, judge labels,
and confidence scores. Second, we use these estimates to construct
recalibrated decisions and select routing policies. The linear-fractional
structure of $F_\beta$ yields successive mixed-integer linear programs (MILPs).
\textbf{(iii) Theory:}
We establish a vanishing regret bound for the routing performance, with
logarithmic dependence on the number of LLM judges. Under a Tsybakov-type margin condition
\citep{tsybakov2004optimal}, we derive faster regret rates. We also prove a population
``no-harm'' property: optimal recalibration cannot reduce performance
and yields a strict improvement when raw decisions are not perfectly calibrated. We give conditions under which estimation preserves
this improvement.
\textbf{(iv) Application:}
We apply ReCal-Route to VLM safety screening at a technology company.
With 20 selected plans with salient efficiency-cost tradeoff,
ReCal-Route improves on the competing methods in mean $F_1$ across budgets. We also evaluate
their routing policies after post-call recalibration.

\section{Framework}
\label{sec:setup}

\subsection{Training data}
\label{sec:timing}

We have a static dataset of $n$ labeled items with binary label
$Y\in\{0,1\}$ and context vector $Z\in\mathcal Z$ observed before calling
any LLM judge. In our VLM safety screening application, each item is an
image; $Y=1$ indicates unsafe content (e.g., violence), and $Z$ contains
dummy variables indicating which types of objects appear.

We assume access to a pool of $J$ judges, each an LLM API. Calling
judge $j$ incurs cost $c_j\geq0$ and returns a binary label
$y_j\in\{0,1\}$, a numeric confidence score $q_j\in[0,1]$, and potentially
other information. We combine all judge outputs into a vector $x_j$, whose domain is
denoted by $\mathcal X$, and refer to it as a \emph{prediction}.
Absent other information, $x_j=(y_j,q_j)$.
For each item in the dataset, we call each of the $J$ judges to get their predictions.

Following \citet{chen2020frugalml,chen2024frugalgpt}, we consider more than
individual LLM APIs. We also include cascaded judges that combine
predictions from multiple LLMs. For example, with two LLMs $j_1$ and $j_2$,
we can construct two additional judges, $j_1\wedge j_2$ and $j_1\vee j_2$, where
$\wedge$ denotes AND and $\vee$ denotes OR. Their final answers are
$\min\{y_{j_1},y_{j_2}\}$ and $\max\{y_{j_1},y_{j_2}\}$, respectively. Similarly, we can
construct more complicated cascaded judges such as $(j_1\wedge j_2)\vee j_3$.
Cascading has
proved effective across a range of LLM applications
\citep[e.g.,][]{dekoninck2025unified}. For our routing problem, these simple Boolean operations substantially
enrich the plan space without additional data collection costs: the
labels of a cascaded judge can be computed directly from the labels
already collected from its constituent judges.

To avoid confusion, we refer to any singleton or cascaded judge as a
\emph{plan}.
Let $\mathcal A$ be a fixed finite collection of such call
plans and $c_a$ be the cost of calling plan $a\in\mathcal A$.
Importantly, $c_a$ can be much smaller than the total cost of all models
involved in the plan. For example, for $a=j_1\wedge j_2$, $c_a=c_{j_1}$ when
judge $j_1$ outputs a negative label, since $\min\{y_{j_1},y_{j_2}\}=0$ regardless
of judge $j_2$'s output.
Similarly, we denote by $y_a$ and $x_a$ the labels and whole prediction
produced by plan $a$. When $a$ involves multiple LLM judges, the dimensions
of $y_a$ and $x_a$ can vary across items because of early stopping. For
example, when $a=j_1\wedge j_2$, $y_a$ contains only judge $j_1$'s label if
$y_{j_1}=0$, and both judges' labels otherwise.
Although AND and OR are commutative, $j_1\wedge j_2$
and $j_2\wedge j_1$ are distinct plans because they query the judges in
different orders and potentially stop after the first call. The same applies
to $j_1\vee j_2$ and $j_2\vee j_1$.

\subsection{Raw and recalibrated routing}
\label{sec:raw-recalibrated-routing}

The routing problem is to learn a \emph{router}
$\pi:\mathcal Z\to\mathcal A$ that selects a plan using the observed
context to optimize the objective in Section~\ref{sec:classification},
subject to $\E[c_{\pi(Z)}]\le B$, where $B$ is the available budget per
item. Our theoretical analysis assumes no distribution shift between
training and deployment.

At deployment, for an item with context $z$, the router chooses plan
$\pi(z)$, obtains the judge label $y_{\pi(z)}$, and incurs cost
$c_{\pi(z)}$. We refer to this formulation as \emph{raw routing}, as the
prediction is dictated by the LLM judges. Using the judges' predictions
as the final output is common practice in the LLM routing literature
\citep[e.g.,][]{chen2020frugalml,chen2024frugalgpt,ong2025routellm,dekoninck2025unified}.

While raw routing is standard for general LLM queries with unstructured
responses, it need not be ideal for LLM judge routing, where the final
output is a binary label. Using the training data described in
Section~\ref{sec:timing}, we can recalibrate the label $y_a$ by fitting a
prediction model for the ground truth $Y$ using the context $Z$ and the
prediction $X_a$ returned by each plan $a\in\mathcal A$. Specifically,
we can fit a simple model, such as a linear model or a shallow neural
network, to obtain an estimate $\widehat p_a(z,x)$ of
\begin{equation*}
 p^\star_a(z,x)\triangleq\Pp(Y=1\mid Z=z,X_a=x),
\end{equation*}
and choose a threshold $\widehat t$ to convert
the probability estimate into a binary predicted label.

For recalibrated routing, a \emph{routing policy} $g=(\pi,p,t)$ combines
a router $\pi$, a collection of conditional probability estimates
$p=\{p_a:a\in\mathcal A\}$, where
$p_a:\mathcal Z\times\mathcal X\to[0,1]$, and a threshold $t\in[0,1]$.
We refer to $(p,t)$ as nuisance parameters and write
\begin{equation}
\label{eq:plan-predicted-label}
 h_{a,t}(z,x)=\ind\{p_a(z,x)>t\}
\end{equation}
for the final predicted label if plan $a$ were chosen given context $z$
and prediction $x$. We will justify the optimality of the thresholding
rule in Step~\ref{sec:threshold} of Section~\ref{sec:method}.

At deployment, for an item with context $z$ and prediction $x$ returned
by the selected plan $\pi(z)$, the routing policy $g=(\pi,p,t)$ replaces
the raw label $y_{\pi(z)}$ with
\begin{equation}
\label{eq:recalibrated-routing-label}
 \widehat Y_g
 =h_{\pi(Z),t}(Z,X_{\pi(Z)}).
\end{equation}
When the raw labels are poorly calibrated
for some contexts or types of predictions, such as positive labels
with low confidence, recalibration can substantially improve the final
decisions without collecting more data or making additional LLM calls.

\subsection{Classification metrics}
\label{sec:classification}

With the definition of $\widehat Y_g$ in \eqref{eq:recalibrated-routing-label},
we can define the classification metrics as follows:
\[
\begin{aligned}
 \TP(g)&=\E[Y\widehat Y_g], &
 \FP(g)&=\E[(1-Y)\widehat Y_g],\\
 \FN(g)&=\E[Y(1-\widehat Y_g)], &
 \TN(g)&=\E[(1-Y)(1-\widehat Y_g)],
\end{aligned}
\]
where $\TP, \FP, \FN, \TN$ stand for true positive, false positive, false negative and true negative. Following the standard practice,
we focus on the $F_\beta$ objective, for $\beta>0$:
\begin{equation}
\label{eq:fbeta}
 F_\beta(g)
 =\frac{(1+\beta^2)\TP(g)}
 {\Pp(\widehat Y_g=1)+\beta^2\Pp(Y=1)}.
\end{equation}
The $F_\beta$ metric unifies precision as $\beta\to0$, recall as
$\beta\to\infty$, and the $F_1$ score at $\beta=1$.
Given nuisance parameters $(p,t)$, budget-constrained recalibrated routing
can be formulated as a population optimization problem:
\begin{equation*}
 \max_{\pi}\;F_\beta(\pi,p,t)
 \quad\mathrm{s.t.}\quad \E[c_{\pi(Z)}]\le B.
\end{equation*}
In contrast to the objectives considered in existing work
\citep[e.g.,][]{chen2024frugalgpt,hu2024routerbench,ong2025routellm,dekoninck2025unified,zhang2025avengers,li2026wiserouter},
the $F_\beta$ objective is a nonlinear functional of the distribution of
$(Y,Z,X)$: it is a ratio of moments, including $\TP(g)$ and
$\Pp(\widehat Y_g=1)$, as shown in \eqref{eq:fbeta}.

\section{Method}
\label{sec:method}
In this section, we describe ReCal-Route, which consists of six
steps: (1) forming a partition of $\mathcal Z$ such that the router depends
on $Z$ only through the cell it belongs to; (2) estimating the nuisance parameters
$p=\{p_a:a\in\mathcal A\}$; (3) solving for the optimal threshold at a
given value of auxiliary variable $\phi$; (4) optimizing the router via an MILP; (5) updating
$\phi$ and selecting the best feasible iterate; and (6) estimating $\widehat p$ and $\widehat t$ using all training data.
Figure~\ref{fig:recal-route-pipeline} below illustrates the pipeline.

\begin{figure}[H]
\centering
\resizebox{.82\linewidth}{!}{%
\begin{tikzpicture}[x=1bp,y=-1bp]
\node[anchor=north west,inner sep=0pt] at (0,0) {\includegraphics{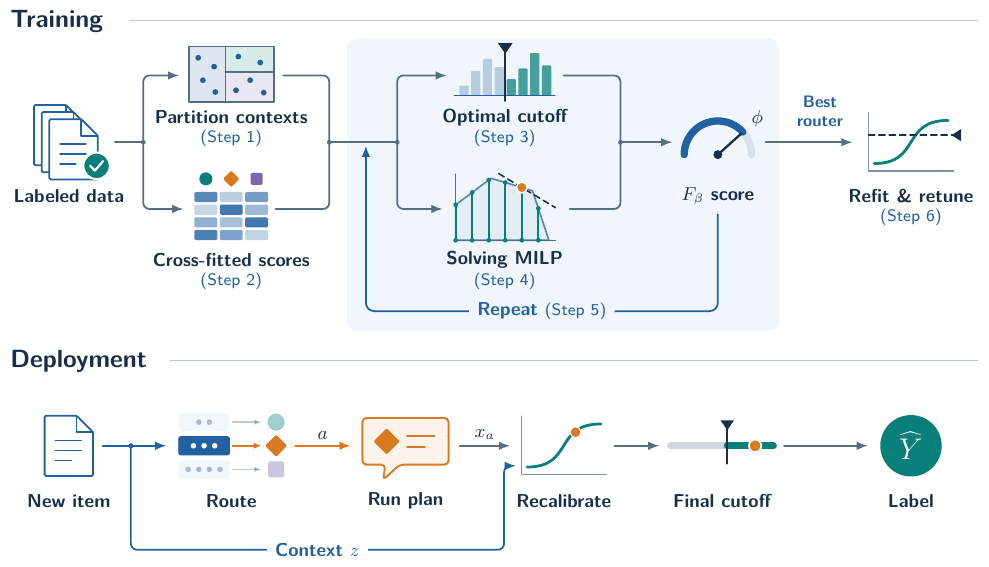}};
\fill[white] (406,90) rectangle (469,100);
\end{tikzpicture}}
\caption{Illustration of the ReCal-Route algorithm}
\label{fig:recal-route-pipeline}
\end{figure}
\refstepcounter{methodstep}
\label{sec:partition}
\noindent \textbf{Step \themethodstep: context partition.}
To control routing complexity and improve interpretability, we learn a
coarse partition $\chi$ of context $Z$ into $K$ cells, assigning one plan
per cell: $\pi(z)=\pi_{\chi(z)}$. This gives a finite binary parametrization
of the router (Step~\ref{sec:optimization}). We use quantile bins of a
learned scalar summary of $Z$, as detailed in
Appendix~\ref{app:quant_partitions}.

\medskip
\refstepcounter{methodstep}
\label{sec:pipeline_ovr}
\noindent \textbf{Step \themethodstep: cross-fitting conditional probabilities.}
For item $i$ in the training set, we have access to
$(Y_i,Z_i,(X_{ia},c_{ia})_{a\in\mathcal A})$.
To reduce bias in estimating $p_a^\star(z,x)$, we split the data into
$V$ folds, where $V=O(1)$ is a constant. For each held-out fold $v$, we use only items outside $v$ to
fit prediction models for $Y$ using $Z$ and each plan's prediction $X_a$.
We fix a single loss $\ell$, prediction model, and regularizer $\operatorname{pen}(\cdot)$.
For each plan $a$, let $\Phi_a$ be its fixed, finite-dimensional feature map with intercept terms and $\theta$
its coefficient vector. The per-item training loss is
\begin{equation*}
 \ell_a(\theta)
 := \ell\bigl(Y,\Phi_a(Z,X_a)^\top\theta\bigr)+\operatorname{pen}(\theta).
\end{equation*}
Write $\widehat p_a^{(-v)}(z,x_a)
=\psi\bigl(\Phi_a(z,x_a)^\top\widehat\theta_a^{(-v)}\bigr)$
for the resulting estimator for plan $a$, where $\psi$ is a nondecreasing link function
and $\widehat\theta_a^{(-v)}$ is the coefficient vector fitted outside fold $v$.
For example, we use linear regression with squared loss
$\ell(y,\hat y)=(y-\hat y)^2$ and clipped identity link
$\psi(\hat y)=\min\{1,\max\{0,\hat y\}\}$
or logistic regression with logistic loss
$\ell(y,\hat y)=\log(1+e^{\hat y})-y\hat y$ and logistic link
$\psi(\hat y)=(1+e^{-\hat y})^{-1}$,
both with ridge regularization
$\operatorname{pen}(\theta)=\tfrac{\lambda}{2}\|b\|_2^2$
for some $\lambda\ge 0$.
For each $i\in v$, compute
$\widehat p_{ia}^{(-v)}=\widehat p_a^{(-v)}(Z_i,X_{ia})$.

For a cascaded plan $a$, we use the estimated conditional probabilities
corresponding to the activated components. For example, when $a=j_1\wedge j_2$,
\[
\widehat p_{j_1\wedge j_2}(z,x_{j_1\wedge j_2})
=
\begin{cases}
\widehat p_{j_1}(z,x_{j_1}), & y_{j_1}=0,\\
\widehat p_{j_1j_2}(z,x_{j_1},x_{j_2}), & y_{j_1}=1.
\end{cases}
\]

\medskip
\refstepcounter{methodstep}
\label{sec:threshold}
\noindent \textbf{Step \themethodstep: solving for the optimal threshold (for a fixed router $\pi$).}
Optimizing \eqref{eq:fbeta} is a fractional optimization problem where
a common solution is linearization.
Set $\rho=\Pp(Y=1)>0$. For a trial level $\phi$,
and fixed plan-specific binary decision rules $h=\{h_{a,t}:a\in\mathcal A\}$
in the form of \eqref{eq:plan-predicted-label},
the transformed objective is
\begin{equation}
\label{eq:dinkelbach-score}
 Q_\phi(\pi)
 =\E\!\left[\bigl((1+\beta^2)Y-\phi\bigr)
 h_{\pi(Z),t}(Z,X_{\pi(Z)})\right]-\phi\beta^2\rho.
\end{equation}
For fixed $h$, \eqref{eq:fbeta} and \citet{dinkelbach1967} give
\begin{equation}
\label{eq:dinkelbach-optimal-value}
 \max_{\pi:\,\E[C_{\pi(Z)}]\le B}Q_{\phi^\star}(\pi)=0.
\end{equation}
Here, $\phi^\star$ is the maximal attainable $F_\beta$ score among routers
satisfying the budget constraint, with $h$ held fixed.
For any fixed $\phi$ and router $\pi$, conditional on $(Z,X_a)=(z,x)$
with $a=\pi(z)$, predicting $1$ rather than $0$ changes the conditional
contribution to \eqref{eq:dinkelbach-score} by
$(1+\beta^2)p_a^\star(z,x)-\phi$. Thus, with $t=\phi/(1+\beta^2)$,
the Bayes decision rule \citep[see][for $F_1$]{lipton2014thresholding} is
\begin{equation}
\label{eq:fbeta-threshold}
 h_{a,t}^\star(z,x)
 =\ind\!\left\{p_a^\star(z,x)>\frac{\phi}{1+\beta^2}\right\}.
\end{equation}
When $\widehat p=p^\star$, \eqref{eq:fbeta-threshold} gives the optimal
threshold $t=\phi/(1+\beta^2)$ for the transformed objective.
At $\phi=\phi^\star$, \eqref{eq:dinkelbach-optimal-value} connects this
rule to the optimal $F_\beta$ value. Therefore, we set
$\widehat t=\phi/(1+\beta^2)$ for any given $\phi$. We will discuss how
to choose $\phi$ in Step~\ref{sec:phi-update}.

\medskip
\refstepcounter{methodstep}
\label{sec:optimization}
\noindent \textbf{Step \themethodstep: optimizing the router via an MILP (for a fixed threshold $t$).}
Fix the cross-fitted probabilities, a partition $\chi$, and a trial metric value $\phi$.
Write $k_i=\chi(Z_i)$, set $t=\phi/(1+\beta^2)$ as in Step~\ref{sec:threshold}.
We can estimate the $F_\beta$ score
and expected cost for a routing policy $g=(\pi,\widehat p,t)$ with
$d_{ia}=\ind\{\widehat p^{(-v)}_{ia}>t\}$:
\begin{equation}
\label{eq:loo-selection-value}
 \widehat F(g)=
 \frac{(1+\beta^2)\sum_iY_i d_{i,\pi(Z_i)}}
 {\sum_i d_{i,\pi(Z_i)}+\beta^2\sum_iY_i},
 \quad
 \widehat C(g)=\frac1n\sum_i c_{i,\pi(Z_i)}.
\end{equation}

Binary variables $x_{ka}$ assign one plan to each
occupied group. The assignment problem is
\begin{equation}
\label{eq:assignment}
\begin{aligned}
 \widehat Q^\star(\phi)=\max_x\quad
 &\frac1n\sum_{i,a}d_{ia}\{(1+\beta^2)Y_i-\phi\}x_{k_i a}
 -\phi\beta^2\widehat\rho\\[-1mm]
 \text{s.t.}\quad
 &\frac1n\sum_{i,a}c_{ia}x_{k_i a}\le B,\quad
 \sum_{a\in\A}x_{ka}=1,\quad k=1,\ldots,K,\quad x_{ka}\in\{0,1\},
\end{aligned}
\end{equation}
where $\widehat\rho=n^{-1}\sum_iY_i>0$.
For fixed $\phi$, \eqref{eq:assignment} is a mixed-integer linear program.
Its solution gives a router that maps each occupied cell $k$ to the plan
$a$ for which $x_{ka}=1$.

\medskip
\refstepcounter{methodstep}
\label{sec:phi-update}
\noindent \textbf{Step \themethodstep: choosing the trial level.}
If we could solve \eqref{eq:assignment} for every trial value $\phi$,
we could seek an empirical solution to \eqref{eq:fbeta} by finding a value
satisfying the sample analogue of \eqref{eq:dinkelbach-optimal-value}.
We analyze the theoretical properties of this version in
Section~\ref{sec:theory}. In practice, to avoid a costly grid search,
we use an iterative algorithm in the
implementation.
Starting from $\phi=0$, update $\phi$ to $\widehat F(g)$,
recompute decisions, and repeat until a stopping criterion is met.

\medskip
\refstepcounter{methodstep}
\label{sec:refit}
\noindent \textbf{Step \themethodstep: estimating $\widehat p$ and $\widehat t$ on all training data.}
Let $\widehat\pi$ be the router retained in Step~\ref{sec:phi-update}.
We fit the same prediction model, using loss $\ell$ and the same
regularization choice, on all training data to obtain
$\widehat p=\{\widehat p_a:a\in\mathcal A\}$.
With $\widehat\pi$ and $\widehat p$ fixed, we choose the final threshold
$\widehat t$ to maximize training $F_\beta$ using
$\widehat p_{\widehat\pi(Z_i)}(Z_i,X_{i,\widehat\pi(Z_i)})$ directly.
The final policy is $\widehat g=(\widehat\pi,\widehat p,\widehat t)$.

\medskip
Algorithm~\ref{alg:crossfit} summarizes ReCal-Route.
We can consider multiple partitions in Step~\ref{sec:partition} and
loss functions/regularization levels in Step~\ref{sec:pipeline_ovr},
selecting the policy with the highest estimated $F_\beta$.
For example, consider two partitions from our VLM experiments in
Section~\ref{sec:experiments}.
One divides the fitted logistic scores for $Y$ into eight quantile bins.
The other does the same using a different score based on principal
component analysis (Appendix~\ref{app:partition-directions}).
For each partition, we can recalibrate with either ridge regression or
ridge-penalized logistic regression at a fixed penalty level and select
the policy with the highest cross-fitted $F_1$ among the four candidates.
The upper bounds in Section~\ref{sec:theory} cover these choices under
the uniform conditions stated there.
For clarity, we present the algorithm with one partition, loss, and
regularization choice. Our experiments (Section~\ref{sec:experiments}) use
multiple partitions from Appendix~\ref{app:quant_partitions} and linear
and logistic regressions with ridge regularization for recalibration.

\begin{algorithm}[!ht]
\caption{ReCal-Route: Budget Constrained Recalibrated Routing of LLM judges}
\label{alg:crossfit}
\begin{minipage}{0.98\linewidth}
\normalsize\raggedright
\textbf{Input:} training data
$\{(Y_i,Z_i,(X_{ia},c_{ia})_{a\in\mathcal A})\}_{i=1}^n$;
a loss $\ell$, prediction model, and regularization choice;
$K$ cells; $V$ folds; $\beta>0$; budget $B$; stopping rule.
\par\smallskip
\textbf{Training phase}\par
\begin{tabularx}{\linewidth}{@{}r@{\quad}>{\raggedright\arraybackslash}X@{}}
1 & Learn a partition $\chi:\mathcal Z\to\{1,\ldots,K\}$ as in Step~\ref{sec:partition} and $k_i=\chi(Z_i)$ as the group of item $i$.\\[2pt]
2 & Split the training data into $V$ folds as in Step~\ref{sec:pipeline_ovr}.\\
3 & \textbf{for each} held-out fold $v$ \textbf{do}\\
4 & \hspace*{1em}For every call plan $a\in\mathcal A$, fit $\widehat p_a^{(-v)}$ using
      $\{(Y_j,Z_j,X_{ja}):j\notin v\}$ using a fixed loss $\ell$ and probability model.\\
5 & \hspace*{1em}Compute $\widehat p_{ia}^{(-v)}=\widehat p_a^{(-v)}(Z_i,X_{ia})$
      for $i\in v$ and $a\in\mathcal A$.\\
6 & \textbf{end for}\\[3pt]
7 & Initialize $\phi\gets0$.\\
8 & \textbf{repeat}\\
9 & \hspace*{1em}Set $t\gets\phi/(1+\beta^2)$ as in Step~\ref{sec:threshold}.\\
10 & \hspace*{1em}Set $d_{ia}\gets\ind\{\widehat p_{ia}^{(-v)}>t\}$ for each $i\in v$ and $a\in\mathcal A$.\\
11 & \hspace*{1em}Solve the MILP \eqref{eq:assignment} as in Step~\ref{sec:optimization} and
       assign $\pi(z)=a$ for plan $a$ where $x_{\chi(z),a}=1$.\\
12 & \hspace*{1em}Evaluate $g=(\pi,\widehat p,t)$ using \eqref{eq:loo-selection-value};
       retain the feasible pair $(\pi,t)$ with the largest $\widehat F(g)$ seen so far.\\
13 & \hspace*{1em}Update $\phi\gets\widehat F(g)$ as in Step~\ref{sec:phi-update}.\\
14 & \textbf{until} a stopping condition is satisfied.\\
15 & Fix $\widehat\pi$ as the router with largest $\hat{F}(g)$.\\
16 & Fit the same probability model on all training data to obtain $\widehat p=\{\widehat p_a:a\in\mathcal A\}$.\\
17 & Set $a_i=\widehat\pi(Z_i)$ and $s_i=\widehat p_{a_i}(Z_i,X_{ia_i})$, $i=1,\ldots,n$.\\[2pt]
18 & $\displaystyle\widehat t\in\arg\max_{t\in\mathbb R}
      \frac{(1+\beta^2)\sum_iY_i\ind\{s_i>t\}}
      {\sum_i\ind\{s_i>t\}+\beta^2\sum_iY_i}$.\\[4pt]
19 & \textbf{return} $(\chi,\widehat\pi,\widehat p,\widehat t)$.\\
\end{tabularx}
\par\smallskip
\textbf{Deployment phase}\par
For context $z$, call plan $a=\widehat\pi(z)$ to obtain prediction $x_a$,
and return decision $\ind\{\widehat p_a(z,x_a)>\widehat t\}$.
\end{minipage}
\end{algorithm}

\section{Theory}
\label{sec:theory}

\subsection[Setting]{Setting}
\label{sec:setting}
We analyze ReCal-Route (Algorithm~\ref{alg:crossfit}) with
a loss function $\ell$, a fixed regularization choice, and a partition
$\widehat\chi:\mathcal Z\to\{1,\ldots,K\}$ learned from the training
observations in a deterministic class $\mathfrak X$.
The class $\mathfrak X$ consists of all partitions into $K$ ordered
bins of $u^\top\varphi(z)$, where the feature map
$\varphi:\mathcal Z\to\mathbb R^{d_{\varphi}}$ is fixed and both $u\in\mathbb R^{d_{\varphi}}$
and the $K-1$ cutpoints vary.
For a partition $\chi$, let $\Pi(\chi)$ be the class of routers
$\pi(z)=a_{\chi(z)}$ obtained by assigning a plan $a_k\in\mathcal A$
to each cell $k$. Write $\Pi_{\mathfrak X}=\bigcup_{\chi\in\mathfrak X}\Pi(\chi)$.

For example, we can obtain $\widehat\chi$ by first fitting a logistic regression of $Y$ on pre-call context $\varphi(z)$ to obtain $\hat{u}$ as the coefficient vector, then dividing its linear predictor $\hat{u}^{\top}\varphi(z)$ into eight bins
using the training sample octiles (c.f. Appendix~\ref{app:quant_partitions}).
For this partition $\chi$,
we denote $\chi(z)$ as the group of context $z$, being the bin that contains the its linear score. We allow all $20$ selected plans to be possible for each of the $K$ groups, no matter what the resulting partition $\chi$ is. We use this particular formulation of a union of policy classes over the possible partitions to facilitate choosing a partition first from data before routing (c.f. line 1 of Algorithm \ref{alg:crossfit}).

\Needspace{4\baselineskip}
Throughout the section, we will make the following iid assumption.
\begin{assumption}
\label{ass:sampling-costs}
The observations satisfy
$\bigl(Y_i,Z_i,(X_{ia},c_{ia})_{a\in\mathcal A}\bigr)_{i=1}^{n}\stackrel{i.i.d.}{\sim} \bigl(Y,Z,(X_a,C_a)_{a\in\mathcal A}\bigr)$,
with $\rho=\Pp(Y=1)\ge\rho_0>0$ and costs bounded by $c_{\max}$.
We randomly partition the observations into $V$ approximately
equal-sized folds independently of the data.
\end{assumption}

\subsection{Regret bound: slow rate under weaker assumptions}
\label{sec:pipeline-guarantee}
With the fitted probabilities fixed, we compare routers $\pi\in\Pi(\widehat\chi)$
and cutoffs $t\in\mathbb R$ using $\widehat F(g)$ and $\widehat C(g)$
from \eqref{eq:loo-selection-value}. Write
$C_\pi=C(g)=\E[c_{\pi(Z)}]$ for the population cost.
Let $\widehat\theta_a^{(-v)}$ denote the coefficients of the estimates
$\widehat p_a^{(-v)}$ from Step~\ref{sec:pipeline_ovr}, for $v=1,\ldots,V$, and let $\widehat\theta_a$ denote the coefficients of the full-data estimate $\widehat p_a$ from
Step~\ref{sec:refit}.

Assume there exists some pseudo-parameter $\theta_a^\star$ such that
$\widehat p_a^{(-v)}$ converges to
\begin{equation}
\label{eq:plan-probability-fits}
 \bar p_a(z,x)=\psi\{\Phi_a(z,x)^\top\theta_a^\star\}.
\end{equation}
The population model in \eqref{eq:plan-probability-fits} may differ from
$p_a^\star$. Write
\begin{equation*}
 \bar p_\pi=\bar p_{\pi(Z)}(Z,X_{\pi(Z)}),\quad
 \widehat p_\pi^{(-v)}
 =\widehat p_{\pi(Z)}^{(-v)}(Z,X_{\pi(Z)}).
\end{equation*}
Define the error of the conditional probability estimates as follows.
\begin{equation}
\label{eq:screening-score-error}
 a_n=\sup_{\pi\in\Pi_{\mathfrak X}}\max\left\{
 \|\widehat p_\pi-\bar p_\pi\|_\infty,\,
 \max_{1\le v\le V}\|\widehat p_\pi^{(-v)}-\bar p_\pi\|_\infty
 \right\}.
\end{equation}

We also define the oracle analogue of $\bar p_\pi$:
\begin{equation*}
 p_\pi:=p^\star_{\pi(Z)}(Z,X_{\pi(Z)})
 =\Pp(Y=1\mid Z,X_{\pi(Z)}).
\end{equation*}
Define
\begin{equation}\label{eq:oracle-value}
 V_\pi^\star=\sup_d F_\beta\{d(Z,X_{\pi(Z)})\},
\end{equation}
where the supremum is over all binary prediction rules $d$.
Put $\tau_\pi=V_\pi^\star/(1+\beta^2)$.
\begin{assumption}
\label{ass:decision-alignment}
For every router $\pi\in\Pi_{\mathfrak X}$, there is a cutoff $\bar\tau_\pi$ such that
\begin{equation*}
 \ind\{\bar p_\pi>\bar\tau_\pi\}
 =\ind\{p_\pi>\tau_\pi\}\quad\text{almost surely}.
\end{equation*}
\end{assumption}
Assumption~\ref{ass:decision-alignment} permits misspecified probabilities
if thresholding $\bar p_\pi$ recovers the oracle decisions.

The next assumption controls the margins $S_\pi=|p_\pi-\tau_\pi|$
and $\bar S_\pi=|\bar p_\pi-\bar\tau_\pi|$.
This is analogous to the margin condition in the classification literature,
which requires the mass around the Bayes classifier's decision boundary
to be small~\citep{tsybakov2004optimal,yan2018karmic,chzhen2020fscore}.
\begin{assumption}
\label{ass:fixed-partition-regularity}
For all $\pi\in\Pi_{\mathfrak X}$, common fixed constants $L,r_0,\alpha,\nu>0$ and $p>1$
satisfy, for all $0<r\le r_0$ and $v\ge1$,
\begin{equation}
\label{eq:score-boundary-tail}
 \Pp(S_\pi\le r)\le Lr^\alpha,\quad
 \Pp(\bar S_\pi\le r)\le L r^{\alpha/\nu},\quad
 \Pp(\bar S_\pi\le r,\ S_\pi>v r^{1/\nu})\le L r^{\alpha/\nu}v^{-p}.
\end{equation}
\end{assumption}

The third inequality in Eq.~\eqref{eq:score-boundary-tail} may be less
intuitive. It is satisfied, for example, when the margins follow the
power law $\bar S_\pi\asymp S_\pi^\nu$, together with the first inequality,
which is the standard condition in the literature
\citep[e.g.,][]{tsybakov2004optimal}. In particular, when the
model is correctly specified ($p_\pi=\bar p_\pi$), we can take
$\bar\tau_\pi=\tau_\pi$. Then $\bar S_\pi=S_\pi=|p_\pi-\tau_\pi|$,
so the power law holds with $\nu=1$.
When $\nu>1$, $\bar p_\pi$ can be much more compressed toward its cutoff
$\bar\tau_\pi$ than $p_\pi$ is toward $\tau_\pi$.
Thus, vanishing $F_\beta$ regret remains possible with imperfect
recalibration, provided that decisions align and the margins shrink
together.

Let $D=\max_a\dim\Phi_a$.
For $\delta\in(0,1)$ and sufficiently large $C_0$, set
\begin{equation}
\label{eq:rf-main}
\begin{aligned}
e_n(\delta)&=C_0\sqrt{
\frac{KD+(d_{\varphi}+K)\log K+K\log|\mathcal A|+\log(1/\delta)}{n}},\\
b_n(\delta)&=C_0c_{\max}\sqrt{
\frac{(d_{\varphi}+K)\log K+K\log|\mathcal A|+\log(1/\delta)}{n}}.
\end{aligned}
\end{equation}
When $d_{\varphi},D,K,|\mathcal A|,c_{\max}=O(1)$,
both $e_n(\delta)$ and $b_n(\delta)$ are $O(n^{-1/2})$
for fixed $\delta\in(0,1)$.
The following theorem establishes a regret bound.
The proof is in Appendix~\ref{app:proof-pipeline-oracle}.
\begin{theorem}
\label{prop:pipeline-oracle}
Suppose Assumptions~\ref{ass:sampling-costs},
\ref{ass:decision-alignment}, and~\ref{ass:fixed-partition-regularity} hold.
Run Algorithm~\ref{alg:crossfit} with budget $B-b_n(\delta)$
and let $\widehat g$ be the output.
For sufficiently large $n$, with probability at least $1-\delta$,
\begin{equation}
\label{eq:pipeline-feasible}
 C(\widehat g)\le B,\quad
 F_\beta(\widehat g)\ge
 \max_{\pi\in\Pi(\widehat\chi):\,C_\pi\le B-2b_n(\delta)}V_\pi^\star
 -C\{e_n(\delta)+a_n^{(1+\alpha)/\nu}\},
\end{equation}
for a constant $C<\infty$ independent of $n$ and $\delta$, provided
the budget constraint is feasible.
\end{theorem}
Theorem~\ref{prop:pipeline-oracle} provides a statistical guarantee for
ReCal-Route. Under the stated assumptions, optimizing with budget
$B-b_n(\delta)$ yields a policy with expected cost at most $B$ with high
probability and nearly optimal $F_\beta$ within the learned partition
class at budget $B-2b_n(\delta)$. The slack $2b_n(\delta)$ accounts for cost-estimation
errors.

The two terms identify different sources of performance loss:
$e_n(\delta)$ captures sampling uncertainty when comparing routers and decision
thresholds, while $a_n^{(1+\alpha)/\nu}$ measures how errors in estimated
recalibration scores translate into loss in the target metric.
Here, $\alpha$ controls probability mass near the optimal decision
boundary, while $\nu$ controls compression of limiting scores toward
their threshold. Consistency for the true probabilities is unnecessary:
a misspecified limiting score can recover the oracle decisions at an
appropriate threshold under the alignment and margin conditions.

\subsection{Regret bound: fast rate under stronger assumptions}
\label{sec:recalibration-gain}

Empirical bounds remain uniform over the
deterministic class $\Pi_{\mathfrak X}$, while the oracle compares
routers within the realized $\Pi(\widehat\chi)$.
Let
\[
 V_n=\max_{\pi\in\Pi(\widehat\chi):\,C_\pi\le B}V_\pi^\star
\]
be the best
budget-feasible population value in the learned class, and define
\begin{equation*}
 \Delta_\pi=V_n-V_\pi^\star.
\end{equation*}
The value $V_n$ is random; the underlying
distribution may also vary with $n$.

The next assumption restricts the gaps of suboptimal routing policies.
It states that any budget-feasible suboptimal policy has either a constant or an
$O(n^{-\gamma})$ gap from the best budget-feasible router in $\Pi(\widehat\chi)$. The assumption is in
similar spirit to margin conditions in the econometrics
literature~\citep[e.g.,][]{ji2026modelagnostic,semenova2025aggregated}.
Note that Assumption~\ref{ass:active-routes} has a similar
flavor to Assumption~\ref{ass:fixed-partition-regularity}, though they
concern different margins. Assumption~\ref{ass:fixed-partition-regularity}
controls how often $p_\pi$ and $\bar p_\pi$ fall near their respective
decision cutoffs, while Assumption~\ref{ass:active-routes} controls how
close a budget-feasible router's optimal $F_\beta$ score $V_\pi^\star$
can be to the best feasible value $V_n$.

\begin{assumption}
\label{ass:active-routes}
With probability tending to one, there is a nonempty $\Pi_0\subseteq\Pi(\widehat\chi)$
satisfying the following conditions with common constants
$\kappa,\gamma,c,c_\Delta,C_\Delta>0$ independent of the sample and $n$.
For every $\pi\in\Pi_0$, $C_\pi\le B-\kappa$ and
\begin{equation}
\label{eq:active-route-gap-scale}
 \Delta_\pi=0
 \quad\text{or}\quad
 c_\Delta n^{-\gamma}\le\Delta_\pi\le C_\Delta n^{-\gamma}.
\end{equation}
Every $\pi\in\Pi(\widehat\chi)\setminus\Pi_0$ with $C_\pi\le B$ satisfies
$\Delta_\pi\ge c$.
\end{assumption}

This Assumption reflects our modeling of a scenario where we have sufficient data to perform routing optimization, but the gaps between near-optimal policies may be small relative to the sample sizes. Under Assumption \ref{ass:active-routes}, the uniform value-error bound in Theorem~\ref{prop:pipeline-oracle}
can overstate routing regret.
In this case, inferior routers would be filtered out and only an approximately
optimal router could be selected, which would incur little loss.
The proof is given in Appendix~\ref{app:proof-active-route-regret}.

\begin{theorem}
\label{thm:active-route-regret}
\label{thm:localized-screening-cutoff}
Suppose Assumptions~\ref{ass:sampling-costs}, \ref{ass:decision-alignment},
\ref{ass:fixed-partition-regularity}, and~\ref{ass:active-routes}
hold and $a_n=o_p(1)$.
Run Algorithm~\ref{alg:crossfit} with budget $B-b_n(\delta_n)$,
where $\delta_n\downarrow0$ and $\log(1/\delta_n)=o(n)$.
With probability tending to one, the algorithm returns a policy
$\widehat g$ with selected router $\widehat\pi\in\Pi_0$ with
$C(\widehat g)\le B$, and
\begin{equation}
\label{eq:screening-total-gap-rate}
 V_n-F_\beta(\widehat g)
 =\begin{cases}
 O_p\!\left(\{\log(en)/n\}^{(1+\alpha)/(2+\alpha)}+a_n^{(1+\alpha)/\nu}\right),
 &0<\gamma<1/2,\\
 O_p\!\left(\{\log(en)/n\}^{(1+\alpha)/(2+\alpha)}+a_n^{(1+\alpha)/\nu}+n^{-\gamma}\right),
 &\gamma\ge1/2.
 \end{cases}
\end{equation}
\end{theorem}

If $a_n=O_p(n^{-1/2})$, the term $a_n^{(1+\alpha)/\nu}$ in
\eqref{eq:screening-total-gap-rate} is $O_p(n^{-(1+\alpha)/(2\nu)})$.

\subsection{Population gain over raw routing}
\label{sec:population-gain}
Let $r_a$ denote plan $a$'s raw binary decision rule. Fix a router
$\pi$ and let
$d_\pi^{\rm raw}=r_{\pi(Z)}(X_{\pi(Z)})$ be its raw decision, and
$\tau_\pi^\star=V_\pi^\star/(1+\beta^2)$. We prove at the start of Appendix~\ref{app:proof-strict-recalibration-gain} that
\begin{equation}\label{eq:pop_gain}
 V_\pi^\star-F_\beta(d_\pi^{\rm raw})
 =\frac{(1+\beta^2)\,
 \E[|p_\pi-\tau_\pi^\star|\ind\{d_\pi^{\rm raw}\ne\ind\{p_\pi>\tau_\pi^\star\}\}]}
 {\E[d_\pi^{\rm raw}]+\beta^2\rho}.
\end{equation}
Thus, recalibration improves performance where the raw decision lies on the wrong side of the optimal threshold and disagreements farther away increase the gain.

Define the population gain over raw routing by
\begin{equation}
\label{eq:raw-routing-population-gap}
 \Delta^{\rm raw}
 =\max_{\pi\in\Pi(\widehat\chi):\,C_\pi\le B}V_\pi^\star
 -\max_{\pi\in\Pi(\widehat\chi):\,C_\pi\le B}F_\beta(d_\pi^{\rm raw})\ge0.
\end{equation}
The inequality in \eqref{eq:raw-routing-population-gap} holds because
post-call decision rules include the raw decisions.
Let $\widehat g_{\rm raw}$ be the policy learned by raw routing using
the same training data, realized router class $\Pi(\widehat\chi)$, and budget
$B-b_n(\delta_n)$.
Under our conditions, the recalibrated router improves over the raw
router with high probability, evaluated on population $F_\beta$. The proof is given in Appendix~\ref{app:proof-strict-recalibration-gain}.
\begin{theorem}
\label{thm:strict-recalibration-gain}
Under the conditions of Theorem~\ref{thm:active-route-regret}, if some constant
$\Delta_0>0$ satisfies $\Pp(\Delta^{\rm raw}\ge\Delta_0)\to1$, then
\[
 \Pp\{F_\beta(\widehat g)-F_\beta(\widehat g_{\rm raw})
       \ge\Delta_0/2\}\to1.
\]
\end{theorem}

\section{Application: VLM safety screening}
\label{sec:experiments}

We apply ReCal-Route (Algorithm~\ref{alg:crossfit}) to VLM safety screening
at a tech company.
The task is to identify AI-generated 3D content that violates the
moderation policy, using human moderation labels as the ground truth
($Y=1$ for a violation and $Y=0$ otherwise). We study 3,788 items and 6
VLM judges. We evaluate each of the six combinations of input setting
and context on 40 stratified
70/30 training/test splits. The budget $B$ is measured in nominal
cost units (e.g., dollars) per 1,000 items. For a two-judge plan, we
charge for the second judge only when the plan calls it.
To account for splitting uncertainty, we
report mean test $F_1$ over multiple data splits.
Appendix~\ref{app:implementation} gives implementation details.
Appendix~\ref{app:plan-count-results} reports results for all four budgets.

\medskip
\noindent\textbf{Input settings and contexts.}
We evaluate the judges under three input settings: separate rendered views
(render-only), a single composite image of those views (render--mesh grid),
and rendered views together with the creator's text prompt (multimodal).
The dataset substantially oversamples unsafe content and was curated
for model improvement.
Before querying judges, we use either 6 content tags curated by our
collaborating tech company or an off-the-shelf CLIP
embedding \citep{radford2021clip,cherti2023openclip} as context.
We charge 0.1 unit of cost for acquiring the tags and treat CLIP embeddings as free.

\medskip
\noindent\phantomsection\label{sec:experimental-setup}\textbf{Judges and plans.}
The six judges yield 66 candidate plans, including the six singleton
judges and all two-judge cascades formed using $\wedge$ or $\vee$ in
both calling orders. For each setting and split, we apply each plan to
the entire training data. We found that, in all settings, some plans
nearly dominate all others with higher $F_1$ and lower cost. As such,
routing reduces to picking the best instead of optimizing the
efficiency-cost tradeoff. To amplify the tradeoff, we only select a
subset of judges whose mean ratio between $F_1$ to cost is below some
constant. The constant is chosen such that 20 plans are included.
All methods use the same 20 plans at every budget across every split.

\medskip
\noindent \textbf{Competing methods. }We include our $F_1$ router without recalibration (Raw)
and four competing methods:
RouterBench-kNN~\citep{hu2024routerbench},
Avengers-Pro~\citep{zhang2025avengers},
the routing rule of \citet{dekoninck2025unified}
(which we call Unified Router),
and WISERouter~\citep{li2026wiserouter}.
The four competing methods
use their original routing objectives, which are different from $F_1$, with hyperparameters selected
by out-of-fold accuracy subject to the same budget
(Appendix~\ref{app:implementation}). We report results at $B=5.5$. The results
at other budgets are reported in Appendix~\ref{app:plan-count-results}.

\paragraph[Comparison results.]{Comparison results.}
In five of the six settings in Table~\ref{tab:vlm-twenty}, ReCal-Route
outperforms the best competitor with all 40 successful splits by $5.50$--$22.76$
percentage points (pp). With multimodal inputs and tags, no competitor finds
a feasible policy on all 40 splits.
When we optimize $F_1$ without recalibration (Raw), we still
outperform the best such competitor on render-only and render--mesh grid
inputs with both contexts.
When a method finds a feasible policy on fewer than 40 splits, we report its mean test $F_1$ over those splits
and give their number in parentheses.

\begin{table}[H]
\centering
\caption{Mean held-out $F_1$ (\%) with 20 VLM call plans at $B=5.5$.
Parentheses give the number of
successful splits when fewer than 40 are available. A dash indicates none.
We bold the highest mean based on all 40 splits in each column.}
\label{tab:vlm-twenty}
\small
\setlength{\tabcolsep}{3pt}
\begin{tabular*}{\linewidth}{@{\extracolsep{\fill}}lrrrrrr@{}}
\toprule
& \multicolumn{3}{c}{6 content tags} & \multicolumn{3}{c}{CLIP embeddings} \\
\cmidrule(lr){2-4}\cmidrule(l){5-7}
Method & Render-only & Mesh grid & Multimodal & Render-only & Mesh grid & Multimodal \\
\midrule
Raw & 65.14 & 71.96 & 68.49 & 66.80 & 72.93 & 69.28 \\
ReCal-Route & \textbf{83.83} & \textbf{84.18} & \textbf{77.38} & \textbf{85.60} & \textbf{85.12} & \textbf{77.08} \\
\midrule
RouterBench-kNN & 57.41 & 63.26 & 61.72 $(35)$ & 61.69 & 67.01 & 71.58 \\
Avengers-Pro & 61.07 & 66.01 & 67.38 $(39)$ & 66.30 & 72.74 & 70.04 \\
Unified Router & 59.40 & 66.11 & 67.48 $(39)$ & 61.65 & 68.27 & 68.66 \\
WISERouter & -- & -- & 67.50 $(2)$ & -- & -- & -- \\
\bottomrule
\end{tabular*}
\end{table}

\paragraph[How much do competing methods benefit from recalibration?]{How much do competing methods benefit from recalibration?}
In this ablation study, we isolate the value of routing in our scarce high-value actions design by equipping the competing methods with recalibration as well. For each method, we choose the best recalibration model from the same set of possible models as our method by OOF accuracy. Then, fixing the optimized procedure of these methods, we select the optimal threshold for their own accuracy objectives. These recalibrated variants of the competing methods are marked with 
($+R_{\rm acc}$).
The comparison with ReCal-Route
thus reflects differences in both routing policies and selection criteria.

\begin{table}[H]
\centering
\caption{Post-call recalibration ablation at $B=5.5$ with the same 20 plans.
The four competitors use $+R_{\rm acc}$. We average held-out $F_1$ (\%) and
realized cost per 1,000 items over successful splits. We also report the number of splits where each method returns a feasible policy in the "Feasible" column; by design the number of data splits will be the same between the original competing method and its' recalibrated version.
We bold the highest mean $F_1$ among methods that return a feasible policy in all $40$ splits.}
\label{tab:vlm-twenty-recal}
\small
\setlength{\tabcolsep}{3pt}
\begin{tabular*}{\linewidth}{@{\extracolsep{\fill}}l*{3}{rrr}@{}}
\toprule
& \multicolumn{3}{c}{Render-only} & \multicolumn{3}{c}{Render--mesh grid}
& \multicolumn{3}{c}{Multimodal} \\
\cmidrule(lr){2-4}\cmidrule(lr){5-7}\cmidrule(l){8-10}
Method & $F_1$ & Cost & Feasible & $F_1$ & Cost & Feasible & $F_1$ & Cost & Feasible \\
\midrule
\multicolumn{10}{@{}l}{\textit{6 content tags}} \\
ReCal-Route & \textbf{83.83} & 5.219 & 40/40 & \textbf{84.18} & 5.312 & 40/40 & \textbf{77.38} & 5.477 & 40/40 \\
\addlinespace[2pt]
RouterBench-kNN ($+R_{\rm acc}$) & 79.75 & 5.302 & 40/40 & 80.43 & 5.307 & 40/40 & 71.17 & 5.481 & 35/40 \\
Avengers-Pro ($+R_{\rm acc}$) & 80.27 & 5.369 & 40/40 & 79.52 & 5.413 & 40/40 & 70.61 & 5.483 & 39/40 \\
Unified Router ($+R_{\rm acc}$) & 79.79 & 5.265 & 40/40 & 80.21 & 5.327 & 40/40 & 68.39 & 5.465 & 39/40 \\
WISERouter ($+R_{\rm acc}$) & -- & -- & 0/40 & -- & -- & 0/40 & 66.25 & 5.475 & 2/40 \\
\midrule
\multicolumn{10}{@{}l}{\textit{CLIP embeddings}} \\
ReCal-Route & \textbf{85.60} & 4.983 & 40/40 & 85.12 & 5.219 & 40/40 & 77.08 & 5.482 & 40/40 \\
\addlinespace[2pt]
RouterBench-kNN ($+R_{\rm acc}$) & 84.75 & 5.411 & 40/40 & 85.40 & 5.401 & 40/40 & 75.80 & 5.452 & 40/40 \\
Avengers-Pro ($+R_{\rm acc}$) & 84.63 & 5.426 & 40/40 & 84.84 & 5.456 & 40/40 & 73.82 & 5.438 & 40/40 \\
Unified Router ($+R_{\rm acc}$) & 85.40 & 5.546 & 40/40 & \textbf{85.52} & 5.537 & 40/40 & \textbf{77.18} & 5.464 & 40/40 \\
WISERouter ($+R_{\rm acc}$) & -- & -- & 0/40 & -- & -- & 0/40 & -- & -- & 0/40 \\
\bottomrule
\end{tabular*}
\end{table}

Post-call recalibration improves $F_1$ in all 15 comparisons
with results on all 40 splits. ReCal-Route still performs the best
in all three tag settings and with CLIP on render-only inputs
(Table~\ref{tab:vlm-twenty-recal}). With CLIP on the render--mesh grid,
we lose $0.40$ pp to recalibrated Unified Router but spend $5.7\%$ less
($5.219$ versus $5.537$). With multimodal CLIP contexts,
ReCal-Route is on par with recalibrated Unified Router in terms of both
$F_1$ and cost. The overall results for the other budgets are largely
similar and are presented in Appendix~\ref{app:plan-count-results}.

\FloatBarrier
\section{Conclusion and Limitations}
\label{sec:limitations}

We formulate routing for LLM judges as constrained nonlinear policy
learning that directly optimizes $F_\beta$ under a budget.
ReCal-Route combines cross-fitted conditional probability estimates with
MILP-based routing and threshold selection. Unlike most other routers,
we add a post-call recalibration layer that uses context and returned judge
outputs without extra cost. Under stated
assumptions, we establish regret rates for our procedure and a no-harm
property of population recalibration. For the real-world VLM safety screening
application at a tech company, ReCal-Route improves
on competing methods in $F_1$ across budgets and contexts.
Moreover, we found that recalibration is a simple yet useful
technique that can improve upon all other routers.

\bibliographystyle{plainnat}
\bibliography{recalroute}

\clearpage
\appendix

\section{Proofs of Theorems~\ref{prop:pipeline-oracle}--\ref{thm:strict-recalibration-gain}}
\label{app:proofs}

\subsection{Additional notation and lemmas}
\label{app:upper-bound-notation}
For a router $\pi$, write $U_\pi=(Z,X_{\pi(Z)})$ for its returned evidence, including context, predicted labels (outputs), and numeric confidence scores.
To describe the shrinking policy value gaps in Assumption~\ref{ass:active-routes},
we allow the population distribution to vary with $n$ and write it as $P_n$.
In our assumptions and analysis bounds, we use absolute constants in the assumptions
which are uniform in $n$. Throughout Appendix~\ref{app:proofs}, write
$\mathbb P f=\E_{P_n}[f]$ for the population expectation, $\mathbb P_n f$ for the
full-sample average, and $\mathbb P_{n}^{(v)} f$ for the average over fold $v$.
For a learned function $f$, we also use $\mathbb P f$ as shorthand for its population value, evaluated on an independent observation.
We use $p_a^{(-v)}$ to denote the cross-fitted probability using all but the $v$-th fold and $\hat{p}_a$ to denote the fit using full data.
For a router $\pi$, the cross-fitted and full-data probabilities are, respectively,
\[
 \widehat p_\pi^{(-v)}=p_{\pi(Z)}^{(-v)}(U_\pi),\quad v=1,\ldots,V,
 \quad
 \widehat p_\pi=\widehat p_{\pi(Z)}(U_\pi).
\]

We present a lemma that will be used repeatedly.
\begin{lemma}
\label{lem:crossfit-uniform}
Suppose Assumptions~\ref{ass:sampling-costs},
\ref{ass:decision-alignment}, and~\ref{ass:fixed-partition-regularity} hold.
Let $I_v$ contain the indices in fold $v$ with $\omega_v=|I_v|/n$.
Put $d_{\pi,t}^{(-v)}=\ind\{\widehat p_\pi^{(-v)}>t\}$ and
define
\[
 F_{\beta,\mathrm{mix}}^-(\pi,t)=
 \frac{(1+\beta^2)\sum_{v=1}^V\omega_v
 \mathbb P(Yd_{\pi,t}^{(-v)})}
 {\sum_{v=1}^V\omega_v \mathbb P d_{\pi,t}^{(-v)}+\beta^2\rho}.
\]
For the full-data decision $d_{\pi,t}=\ind\{\widehat p_\pi>t\}$,
write $\widehat F_\beta(d_{\pi,t})$ and $F_\beta(d_{\pi,t})$ for its empirical
and population values. For sufficiently large $C_0$ in
\eqref{eq:rf-main}, with probability at least $1-\delta$,
\begin{equation}
\label{eq:crossfit-uniform-event}
\begin{aligned}
 \sup_{\pi,t}
 |\widehat F(\pi,\widehat p,t)-F_{\beta,\mathrm{mix}}^-(\pi,t)|
 &\le e_n(\delta),\\
 \sup_{\pi,t}
 |\widehat F_\beta(d_{\pi,t})-F_\beta(d_{\pi,t})|
 &\le e_n(\delta),\\
 \sup_{g=(\pi,p,t)}|\widehat C(g)-C_\pi|&\le b_n(\delta).
\end{aligned}
\end{equation}
\end{lemma}
\begin{proof}
\label{app:single-index-complexity}
\leavevmode Fix a partition $\chi$ with $K$ cells and a plan $a_k\in\mathcal A$ for cell $k=1,\ldots,K$. Write
\begin{equation}\label{eq:cell-index-decision}
 k_i=\chi(Z_i),\quad
 s_i=\theta_{a_{k_i}}^\top\Phi_{a_{k_i}}(Z_i,X_{i,a_{k_i}}),\quad
 d_i=\ind\{\psi(s_i)>t\}.
\end{equation}
In \eqref{eq:cell-index-decision}, monotonicity of $\psi$ implies
\begin{equation}\label{eq:finite-index-cutoff}
 d_i=\ind\{s_i>c\},\quad
 c=\begin{cases}
 \max_{i:d_i=0}s_i,&\text{some }d_i=0,\\
 \min_i s_i-1,&\text{all }d_i=1 .
 \end{cases}
\end{equation}
We derive bounds on the VC (subgraph) dimensions for the cost class
$\mathcal C=\{c_{\pi(Z)}:\pi\in\Pi_{\mathfrak X}\}$ and the decision class
$\mathcal D=\{\widehat Y_g:g=(\pi,p,t),\,\pi\in\Pi_{\mathfrak X}\}$,
where $t\in[0,1]$ and $p_a(z,x)=\psi\{\Phi_a(z,x)^\top\theta_a\}$
with arbitrary coefficients $\theta_a$ for each $a\in\mathcal A$:
\begin{equation}\label{eq:routed-vc-dimensions}
\begin{aligned}
 \operatorname{VC}_{\rm subgraph}(\mathcal C)
 &=O\bigl(K\log|\mathcal A|+(d_{\varphi}+K)\log K\bigr),\\
 \operatorname{VC}(\mathcal D)
 &=O\bigl(K\log|\mathcal A|+(d_{\varphi}+K)\log K+KD\bigr).
\end{aligned}
\end{equation}
\Needspace{10\baselineskip}
\noindent To prove \eqref{eq:routed-vc-dimensions}, first write \eqref{eq:finite-index-cutoff}
as a single halfspace $d_i=\ind\{b^\top x_i^\chi>0\}$ for a fixed partition $\chi$, where
\begin{equation}\label{eq:routed-block-features}
 x_{ik}=(1,\Phi_{a_k}(Z_i,X_{i,a_k})^\top)^\top,\quad
 x_i^\chi=(\ind\{k_i=k\}x_{ik})_{k=1}^K
\end{equation}
and
\begin{equation}\label{eq:routed-block-halfspace}
 b_k=(-c,\theta_{a_k}^\top)^\top,\quad
 b=(b_1^\top,\ldots,b_K^\top)^\top.
\end{equation}
Thus $b^\top x_i^\chi=b_{k_i}^\top x_{i k_i}=s_i-c$. Note that
\begin{equation}\label{eq:routed-block-dimension}
 \dim x_i^\chi=\sum_{k=1}^K(1+\dim\Phi_{a_k})\le K(D+1).
\end{equation}

\noindent Next, we let the partition $\chi$ vary. With ordered cutpoints $h_1,\ldots,h_{K-1}$, we have
\begin{equation}\label{eq:partition-comparison-array}
 k_i=1+\sum_{\ell=1}^{K-1}\ind\{u^\top\varphi(Z_i)>h_\ell\}.
\end{equation}
Thus one vector $(u,h_1,\ldots,h_{K-1})$ determines all $n(K-1)$ comparisons
in \eqref{eq:partition-comparison-array}.

Fix $\mathbf a=(a_1,\ldots,a_K)\in\mathcal A^K$.
Let $\mathcal C_{\mathbf a}$ and $\mathcal D_{\mathbf a}$ be the subclasses of
$\mathcal C$ and $\mathcal D$, respectively, obtained by restricting routers to
$\pi(z)=a_{\chi(z)}$ as $\chi$ varies over $\mathfrak X$.
In $\mathcal D_{\mathbf a}$, the coefficients $\theta_a$ and cutoff $t$ also vary.
Let $h=(h_1,\ldots,h_{K-1})$.
To apply \citet[Theorem~1]{blumsharma2025piecewise}, we identify the boundary
functions and piece functions in their Definition~1 as follows.
\begin{equation}\label{eq:routing-dual-functions}
\begin{aligned}
 g_{i\ell}(u,h)&=\ind\{u^\top\varphi(Z_i)-h_\ell>0\},
 &\ell&=1,\ldots,K-1,\\
 f^{\rm cost}_{ik}(b)&=c_{i,a_k},\quad
 f^{\rm dec}_{ik}(b)=\ind\{b_k^\top x_{ik}>0\},
 &k&=1,\ldots,K.
\end{aligned}
\end{equation}
Let $v_g,v_{\rm cost},v_{\rm dec}$ denote their respective dual pseudo-dimensions.
The halfspaces and constants in \eqref{eq:routing-dual-functions} give
\begin{equation}\label{eq:routing-dual-dimensions}
 v_g\le d_{\varphi}+K-1,\quad v_{\rm cost}=0,\quad v_{\rm dec}\le K(D+1).
\end{equation}
By \citet[Theorem~1]{blumsharma2025piecewise} and \eqref{eq:routing-dual-dimensions},
\begin{equation}\label{eq:routing-fixed-assignment-vc}
\begin{aligned}
 \operatorname{VC}_{\rm subgraph}(\mathcal C_{\mathbf a})
 &=O(v_{\rm cost}+v_g\log K)=O\bigl((d_{\varphi}+K)\log K\bigr),\\
 \operatorname{VC}(\mathcal D_{\mathbf a})
 &=O(v_{\rm dec}+v_g\log K)=O\bigl(KD+(d_{\varphi}+K)\log K\bigr).
\end{aligned}
\end{equation}
For $\mathcal H\in\{\mathcal C,\mathcal D\}$, the pseudo-dimension satisfies
\begin{equation}\label{eq:routing-assignment-union}
 \operatorname{Pdim}\Bigl(\bigcup_{\mathbf a\in\mathcal A^K}\mathcal H_{\mathbf a}\Bigr)
 =O\Bigl(\max_{\mathbf a\in\mathcal A^K}\operatorname{Pdim}(\mathcal H_{\mathbf a})
 +K\log|\mathcal A|\Bigr)
\end{equation}
Substituting \eqref{eq:routing-fixed-assignment-vc} into \eqref{eq:routing-assignment-union}
gives \eqref{eq:routed-vc-dimensions}.

Consider any $\mathbb Q\in\{\mathbb P_n,\mathbb P_n^{(1)},\ldots,\mathbb P_n^{(V)}\}$.
Write $m$ for the number of observations averaged by $\mathbb Q$.
Since $V$ is fixed and the fold sizes differ by at most one,
$m\ge\lfloor n/V\rfloor\ge n/(2V)$ for $n\ge V$. For $Y\mathcal D=\{Yd:d\in\mathcal D\}$,
the proof of \citet[Lemma~2.6.18(vi)]{vandervaart1996weak} with $g=Y\in\{0,1\}$ gives
$\operatorname{VC}(Y\mathcal D)\le\operatorname{VC}(\mathcal D)$.

For a class $\mathcal F$ of bounded functions, write
$T_{\mathcal F}(\mathbb Q)=\sup_{f\in\mathcal F}|(\mathbb Q-\mathbb P)f|$
and $v_{\mathcal F}=1+\operatorname{VC}_{\rm subgraph}(\mathcal F)$.
If $0\le f\le1$ for every $f\in\mathcal F$, \citet[Theorem~2.6.7]{vandervaart1996weak} gives,
for $0<\epsilon<1$,
\[
 \sup_Q N(\epsilon,\mathcal F,L_2(Q))
 \le (A/\epsilon)^{2v_{\mathcal F}}
\]
for a universal $A$. By Assumption~\ref{ass:sampling-costs}, conditional on the fold
indices, $\mathbb Q$ averages $m$ i.i.d. observations with law $\mathbb P$. Applying \citet[Theorem~2.14.9]{vandervaart1996weak}
to $\mathcal F$ with exponent $2v_{\mathcal F}$ gives, for
$x\ge C\sqrt{v_{\mathcal F}}$,
\[
 \Pp\{\sqrt m\,T_{\mathcal F}(\mathbb Q)>x\}
 \le \left(\frac{B_0x}{\sqrt{2v_{\mathcal F}}}\right)^{2v_{\mathcal F}}
 e^{-2x^2}\le e^{-x^2},
\]
where $B_0$ depends only on $A$. The second inequality uses
$\log(B_0u)\le u^2$ for $u=x/\sqrt{2v_{\mathcal F}}\ge C/\sqrt2$
and sufficiently large $C$. Taking
$x=C\sqrt{v_{\mathcal F}+\log(1/\eta)}$ with $C\ge1$ gives, for $0<\eta<1$,
\begin{equation}\label{eq:moment-uniform-tail}
 \Pp\left\{T_{\mathcal F}(\mathbb Q)>
 C\sqrt{\frac{v_{\mathcal F}+\log(1/\eta)}m}\right\}
 \le\eta.
\end{equation}

Since the bound in \eqref{eq:moment-uniform-tail} holds conditional
on the fold indices, it also holds unconditionally.

For $c_{\max}>0$, the class
$\mathcal C/c_{\max}=\{f/c_{\max}:f\in\mathcal C\}$ takes values in $[0,1]$.
Scaling each subgraph threshold by $1/c_{\max}$ preserves all comparisons,
so $v_{\mathcal C/c_{\max}}=v_{\mathcal C}$. By linearity,
\begin{equation}\label{eq:cost-deviation-rescaling}
 \sup_{g=(\pi,p,t)}|\widehat C(g)-C_\pi|
 =\sup_{f\in\mathcal C}|(\mathbb P_n-\mathbb P)f|
 =c_{\max}\sup_{f\in\mathcal C}
   \left|(\mathbb P_n-\mathbb P)\frac{f}{c_{\max}}\right|
 =c_{\max}T_{\mathcal C/c_{\max}}(\mathbb P_n).
\end{equation}
Let $E_{\rm cost}$ be the event
\[
 \sup_{g=(\pi,p,t)}|\widehat C(g)-C_\pi|
 > Cc_{\max}\sqrt{\frac{v_{\mathcal C}+\log(1/\eta)}{n}}.
\]
Equations~\eqref{eq:moment-uniform-tail} and \eqref{eq:cost-deviation-rescaling}
give $\Pp(E_{\rm cost})\le\eta$. If $c_{\max}=0$, then
$\widehat C(g)=C_\pi=0$ for every $g$, so $\Pp(E_{\rm cost})=0$.

For each of the $V+1$ averages $\mathbb Q$ and each
$\mathcal F\in\{\mathcal D,Y\mathcal D,\{Y\}\}$, let
$E_{\mathcal F,\mathbb Q}$ denote the event in \eqref{eq:moment-uniform-tail}.
Taking $\eta=\delta/\{3(V+1)+1\}$, the union bound gives
\[
\begin{aligned}
 \Pp\left(E_{\rm cost}\cup\bigcup_{\mathbb Q}\bigcup_{\mathcal F}
 E_{\mathcal F,\mathbb Q}\right)
 &\le \Pp(E_{\rm cost})+
 \sum_{\mathbb Q}\sum_{\mathcal F}\Pp(E_{\mathcal F,\mathbb Q})\\
 &\le \eta+3(V+1)\eta=\delta.
\end{aligned}
\]
Since $V$ is fixed and $m\ge n/(2V)$,
\[
 C\sqrt{\frac{v_{\mathcal F}+\log(1/\eta)}m}
 \le C'\sqrt{\frac{v_{\mathcal F}+\log(1/\delta)}n}.
\]
For $K\ge2$ or $|\mathcal A|\ge2$,
$K\log|\mathcal A|+(d_\varphi+K)\log K\ge\log 2$.
Thus the constant term in $v_{\mathcal C}$ is absorbed by the cost bound.
Substituting \eqref{eq:routed-vc-dimensions} and using \eqref{eq:rf-main}
with sufficiently large $C_0$ gives, with probability at least $1-\delta$,
\begin{equation}\label{eq:fold-moment-deviations}
 \max_{\mathbb Q}\sup_d\max_{f\in\{d,Yd,Y\}}|(\mathbb Q-\mathbb P)f|
 \le C e_n(\delta)/C_0,\quad
 \sup_{g=(\pi,p,t)}|\widehat C(g)-C_\pi|\le b_n(\delta).
\end{equation}
The folds may use different rules $d_v$. For $f_v\in\{d_v,Yd_v,Y\}$, \eqref{eq:fold-moment-deviations} still gives
\begin{equation}\label{eq:weighted-fold-deviation}
 \left|\sum_v\omega_v(\mathbb P_{n}^{(v)}-\mathbb P)f_v\right|
 \le\sum_v\omega_v\sup_{f_v}|(\mathbb P_{n}^{(v)}-\mathbb P)f_v|
 \le C e_n(\delta)/C_0 .
\end{equation}

It remains to pass from moments to $F_\beta$.
Take $d_v\in\{d_{\pi,t},d_{\pi,t}^{(-1)},\ldots,d_{\pi,t}^{(-V)}\}$.
Define the empirical and population numerators
\begin{equation}\label{eq:fold-fbeta-numerators}
 \widehat A=(1+\beta^2)\sum_v\omega_v\mathbb P_n^{(v)}(Yd_v),\quad
 A=(1+\beta^2)\sum_v\omega_v\mathbb P(Yd_v),
\end{equation}
and denominators
\begin{equation}\label{eq:fold-fbeta-denominators}
 \widehat H=\sum_v\omega_v\mathbb P_n^{(v)}d_v+\beta^2\mathbb P_n Y,\quad
 H=\sum_v\omega_v\mathbb P d_v+\beta^2\rho.
\end{equation}
Since $A/H\le1$,
\begin{equation}\label{eq:uniform-value-ratio}
 \widehat H\left|\frac{\widehat A}{\widehat H}-\frac A H\right|
 =\left|\widehat A-A-\frac A H(\widehat H-H)\right|
 \le|\widehat A-A|+|\widehat H-H|.
\end{equation}
If $Ce_n(\delta)/C_0\le\rho_0/2$, then
$\widehat H\ge\beta^2(\rho-|\widehat\rho-\rho|)\ge\beta^2\rho_0/2$.
Applying \eqref{eq:fold-moment-deviations} to $d_{\pi,t}$ and
\eqref{eq:weighted-fold-deviation} to $\{d_{\pi,t}^{(-v)}\}_{v=1}^V$,
we obtain from \eqref{eq:uniform-value-ratio} that, uniformly over $\pi,t$,
\begin{equation}\label{eq:uniform-fbeta-ratio-bound}
 \left|\frac{\widehat A}{\widehat H}-\frac A H\right|
 \le \frac{2(|\widehat A-A|+|\widehat H-H|)}{\beta^2\rho_0}
 \le \frac{4C(1+\beta^2)}{\beta^2\rho_0 C_0}e_n(\delta)
 \le e_n(\delta).
\end{equation}
For this choice of $C_0$, the remaining case implies $e_n(\delta)>1$,
so \eqref{eq:crossfit-uniform-event} follows from $0\le F_\beta\le1$
and \eqref{eq:fold-moment-deviations}.
\end{proof}

\subsection{Proof of Theorem~\ref{prop:pipeline-oracle}}
\label{app:proof-pipeline-oracle}
Write $d_\pi^\star=\ind\{p_\pi>\tau_\pi\}$.
By Assumption~\ref{ass:decision-alignment}, for any score $q$,
\begin{equation}\label{eq:aligned-score-perturbation}
 \ind\{q>\bar\tau_\pi\}\ne d_\pi^\star
 \ \Longrightarrow\ (q-\bar\tau_\pi)(\bar p_\pi-\bar\tau_\pi)\le0
 \ \Longrightarrow\ \bar S_\pi\le |q-\bar p_\pi|
 \quad\text{a.s.}
\end{equation}
For $0<r\le r_0$, substitute $u=vr^{1/\nu}$ and apply \eqref{eq:score-boundary-tail} to obtain
\begin{equation}
\label{eq:weighted-boundary-upper}
\begin{aligned}
 \E[S_\pi\ind\{\bar S_\pi\le r\}]
 &=\int_0^\infty\Pp(\bar S_\pi\le r,S_\pi>u)\,du\\
 &\le r^{1/\nu}\Pp(\bar S_\pi\le r)
 +\int_{r^{1/\nu}}^\infty\Pp(\bar S_\pi\le r,S_\pi>u)\,du\\
 &=r^{1/\nu}\left[\Pp(\bar S_\pi\le r)
 +\int_1^\infty\Pp(\bar S_\pi\le r,S_\pi>vr^{1/\nu})\,dv\right]\\
 &\le Lr^{(1+\alpha)/\nu}\left(1+\int_1^\infty v^{-p}\,dv\right)
 =Lr^{(1+\alpha)/\nu}\left(1+\frac1{p-1}\right).
\end{aligned}
\end{equation}
For $r>r_0$, \eqref{eq:weighted-boundary-upper} holds with a larger constant
since $S_\pi\le1$. By \eqref{eq:aligned-score-perturbation} and \eqref{eq:screening-score-error}, for $v=1,\ldots,V$,
\[
 \{d_{\pi,\bar\tau_\pi}\ne d_\pi^\star\}
 \cup\{d_{\pi,\bar\tau_\pi}^{(-v)}\ne d_\pi^\star\}
 \subseteq\{\bar S_\pi\le a_n\}.
\]
Thus, \eqref{eq:weighted-boundary-upper} with $r=a_n$ implies
\[
 \E[S_\pi\ind\{\bar S_\pi\le a_n\}]\le C a_n^{(1+\alpha)/\nu}.
\]

For any binary rule $d$ based on $U_\pi$, conditioning on $U_\pi$ gives
$\mathbb P(Yd)=\mathbb P(p_\pi d)$. Recall the definition of $V_\pi^\star$ in
\eqref{eq:oracle-value}. Hence
\begin{equation}\label{eq:oracle-linear-objective}
 (\mathbb P d+\beta^2\rho)\{F_\beta(d)-V_\pi^\star\}
 =(1+\beta^2)\mathbb P[(p_\pi-\tau_\pi)d]-\beta^2\rho V_\pi^\star.
\end{equation}
Since $0<\beta^2\rho\le\mathbb P d+\beta^2\rho\le1+\beta^2$ and
$\sup_d F_\beta(d)=V_\pi^\star$, the left side of
\eqref{eq:oracle-linear-objective} has supremum zero.
The rule $d_\pi^\star$ maximizes $(p_\pi-\tau_\pi)d$ pointwise.
Subtracting \eqref{eq:oracle-linear-objective} at $d$ from its value at
$d_\pi^\star$ gives
\begin{equation}\label{eq:regret_id}
\begin{aligned}
 (\mathbb P d+\beta^2\rho)\{V_\pi^\star-F_\beta(d)\}
 &=(1+\beta^2)\mathbb P[(p_\pi-\tau_\pi)(d_\pi^\star-d)]\\
 &=(1+\beta^2)\mathbb P[S_\pi\ind\{d\ne d_\pi^\star\}].
\end{aligned}
\end{equation}
Weighting \eqref{eq:regret_id} with $d=d_{\pi,t}^{(-v)}$ by $\omega_v$ and summing over $v$, we get
\[
 V_\pi^\star-F_{\beta,\mathrm{mix}}^-(\pi,t)
 =\frac{(1+\beta^2)\sum_v\omega_v
 \mathbb P[S_\pi\ind\{d_{\pi,t}^{(-v)}\ne d_\pi^\star\}]}
 {\sum_v\omega_v \mathbb P d_{\pi,t}^{(-v)}+\beta^2\rho}.
\]
Thus $F_{\beta,\mathrm{mix}}^-(\pi,t)\le V_\pi^\star$ for every $t$.
The denominators of $F_{\beta,\mathrm{mix}}^-(\pi,\bar\tau_\pi)$ and
$F_\beta(d_{\pi,\bar\tau_\pi})$ are both at least $\beta^2\rho_0$, so
\begin{equation}
\label{eq:screening-approximation-values}
\begin{aligned}
 \sup_t F_{\beta,\mathrm{mix}}^-(\pi,t)
 &\ge V_\pi^\star-Ca_n^{(1+\alpha)/\nu},\\
 \sup_t F_\beta(d_{\pi,t})
 &\ge V_\pi^\star-Ca_n^{(1+\alpha)/\nu}.
\end{aligned}
\end{equation}

The budget buffer lets us compare $\widehat g$ with any $g=(\pi,p,t)$ satisfying $C_\pi\le B-2b_n(\delta)$.
On \eqref{eq:crossfit-uniform-event},
\[
 \widehat C(g)\le B-b_n(\delta)
 \quad\text{and}\quad
 C_{\widehat\pi}\le\widehat C(\widehat g)+b_n(\delta)\le B.
\]
Write $k=(1+\alpha)/\nu$. We apply \eqref{eq:screening-approximation-values}
first to bound the regret of $\widehat\pi$ and then that of $\widehat t$.
\begin{equation}\label{eq:screening-comparator-chain}
\begin{aligned}
 V_\pi^\star-Ca_n^k
 &\le \sup_t F_{\beta,\mathrm{mix}}^-(\pi,t)
 \le \sup_t\widehat F(\pi,\widehat p,t)+e_n(\delta)\\
 &\le \sup_t\widehat F(\widehat\pi,\widehat p,t)+e_n(\delta)
 \le V_{\widehat\pi}^\star+2e_n(\delta),\\
 V_{\widehat\pi}^\star-Ca_n^k
 &\le \sup_t F_\beta(d_{\widehat\pi,t})
 \le \sup_t\widehat F_\beta(d_{\widehat\pi,t})+e_n(\delta)
 \le F_\beta(\widehat g)+2e_n(\delta) .
\end{aligned}
\end{equation}
Adding the two inequalities in \eqref{eq:screening-comparator-chain} and
maximizing over eligible $\pi$ proves \eqref{eq:pipeline-feasible}.

\subsection{Proof of Theorem~\ref{thm:active-route-regret}}
\label{app:proof-active-route-regret}

Throughout the proof, we work on the event in
Assumption~\ref{ass:active-routes}, whose probability tends to one.

\proofstepheading{Disagreement with the oracle.}
For $\pi\in\Pi_{\mathfrak X}$ and a binary rule $d$ based on $U_\pi$,
write the right side of \eqref{eq:regret_id} as
\begin{equation}\label{eq:oracle-weighted-loss}
 L_\pi(d)=(1+\beta^2)\mathbb P[S_\pi\ind\{d\ne d_\pi^\star\}].
\end{equation}
For $0<z\le r_0$, splitting at $S_\pi=z$ and using \eqref{eq:score-boundary-tail} gives
\begin{equation}\label{eq:posterior-disagreement-split}
 P(d\ne d_{\pi}^\star)\le P(S_\pi\le z)+\frac{\mathbb P[S_\pi\ind\{d\ne d_{\pi}^\star\}]}{z}
 \le Lz^\alpha+\frac{L_{\pi}(d)}{(1+\beta^2)z}.
\end{equation}
Set $z=L_\pi(d)^{1/(1+\alpha)}$ in \eqref{eq:posterior-disagreement-split}.
If $z>r_0$, use $1\le(z/r_0)^\alpha$.
Thus
\begin{equation}\label{eq:oracle-disagreement}
 P(d\ne d_\pi^\star)\le C L_\pi(d)^{\alpha/(1+\alpha)}.
\end{equation}
\proofstepheading{Bounding the regret of the selected router.}
Let $\pi^\star$ attain $V_n$. Since $\Delta_{\pi^\star}=0$,
Assumption~\ref{ass:active-routes} gives, for large $n$,
\[
 \pi^\star\in\Pi_0 \quad\text{and}\quad
 C_{\pi^\star}\le B-\kappa\le B-2b_n(\delta_n).
\]
On the cost event in \eqref{eq:crossfit-uniform-event} at $\delta_n$,
\[
 \widehat C((\pi^\star,p,t))\le B-b_n(\delta_n)
 \quad\text{and}\quad C_{\widehat\pi}\le B.
\]
Let $R_n$ be the first supremum in \eqref{eq:crossfit-uniform-event}:
\[
 R_n=\sup_{\pi,t}
 \left|\widehat F(\pi,\widehat p,t)-F_{\beta,\mathrm{mix}}^-(\pi,t)\right|.
\]
Lemma~\ref{lem:crossfit-uniform} at fixed confidence gives $R_n=O_p(n^{-1/2})$.
Applying the first chain in \eqref{eq:screening-comparator-chain} to $\pi^\star$
with error $R_n$ gives
\begin{equation}\label{eq:full-refit-screening-gap}
 0\le \Delta_{\widehat\pi}\le Ca_n^{(1+\alpha)/\nu}+2R_n.
\end{equation}
Since $a_n^{(1+\alpha)/\nu}=o_p(1)$, $\Delta_{\widehat\pi}=o_p(1)$.
By Assumption~\ref{ass:active-routes},
\begin{equation}\label{eq:inactive-router-gap}
 \widehat\pi\in\Pi(\widehat\chi)\setminus\Pi_0,\quad C_{\widehat\pi}\le B
 \quad\Longrightarrow\quad
 \Delta_{\widehat\pi}=V_n-V_{\widehat\pi}^\star\ge c.
\end{equation}
Since $\widehat\pi\in\Pi(\widehat\chi)$ and $\Pp(C_{\widehat\pi}>B)=o(1)$
by \eqref{eq:crossfit-uniform-event}, \eqref{eq:inactive-router-gap} gives
\[
 \Pp(\widehat\pi\notin\Pi_0)\le\Pp(\Delta_{\widehat\pi}\ge c)+o(1)=o(1).
\]

\proofstepheading{Controlling empirical error for decisions close to the oracle.}
For each $\pi\in\Pi_{\mathfrak X}$, let
\[
 \mathcal D_\pi=
 \left\{(z,x)\mapsto\ind\{\theta_{\pi(z)}^\top\Phi_{\pi(z)}(z,x)>c\}
 \ \middle|\ c\in\mathbb R,\ 
 \theta_a\in\mathbb R^{\dim\Phi_a}\ \text{for all }a\in\mathcal A
 \right\}.
\]
For $d\in\mathcal D_\pi$, define
\[
 f_{\pi,d}=\bigl((1+\beta^2)Y-V_\pi^\star\bigr)(d-d_\pi^\star).
\]
By \eqref{eq:regret_id},
\begin{equation}\label{eq:oracle-centered-contrast}
 \mathbb P f_{\pi,d}=-L_\pi(d).
\end{equation}
For $r>0$, define
\begin{equation}\label{eq:router-local-supremum}
 M_n(r)=\sup_{\pi\in\Pi_{\mathfrak X}}
 \sup_{d\in\mathcal D_\pi:\,L_\pi(d)\le r}
 |(\mathbb P_n-\mathbb P)f_{\pi,d}|.
\end{equation}
Let $\mathcal H=\bigcup_{\pi\in\Pi_{\mathfrak X}}\mathcal D_\pi$.
The halfspace argument in Lemma~\ref{lem:crossfit-uniform} gives the VC bound
in \eqref{eq:routed-vc-dimensions} for $\mathcal H$.
By Assumption~\ref{ass:decision-alignment}, we may take
$d_\pi^\star=\ind\{\bar p_\pi>\bar\tau_\pi\}$.
Since $\psi$ is nondecreasing, this rule is a constant or a strict or weak
halfspace. Thus $d$ and $d_\pi^\star$ belong to
$\mathcal H_\pm=\mathcal H\cup\{1-d:d\in\mathcal H\}$.
For $0<\epsilon<1$, \citet[Theorem~2.6.7]{vandervaart1996weak} gives
\begin{equation}\label{eq:router-decision-cover}
 \sup_Q N(\epsilon,\mathcal H_\pm,L_2(Q))\le (C/\epsilon)^C.
\end{equation}
Let $\mathcal F_r$ be the class of functions $f_{\pi,d}$ indexed in
\eqref{eq:router-local-supremum}. Since $V_\pi^\star\in[0,1]$,
\begin{equation}\label{eq:router-contrast-distance}
\begin{aligned}
 \|f_{\pi,d}-f_{\pi',d'}\|_{Q,2}
 &\le (1+\beta^2)\bigl(\|d-d'\|_{Q,2}+\|d_\pi^\star-d_{\pi'}^\star\|_{Q,2}\bigr)
 +|V_\pi^\star-V_{\pi'}^\star|.
\end{aligned}
\end{equation}
Using two $\epsilon/6$-covers from \eqref{eq:router-decision-cover} and an
$\epsilon/6$-net of $[0,1]$ in \eqref{eq:router-contrast-distance} gives
\begin{equation}\label{eq:router-contrast-entropy}
 \sup_Q\log N\bigl(\epsilon(1+\beta^2),\mathcal F_r,L_2(Q)\bigr)
 \le C\log(e/\epsilon).
\end{equation}
Let $C_1\ge1$ be a constant in \eqref{eq:oracle-disagreement} and set
$\delta_r^2=2C_1r^{\alpha/(1+\alpha)}$. By \eqref{eq:oracle-disagreement},
\begin{equation}\label{eq:router-local-variance}
 \frac{\mathbb P f_{\pi,d}^2}{(1+\beta^2)^2}
 \le P(d\ne d_\pi^\star)
 \le C_1 L_\pi(d)^{\alpha/(1+\alpha)}
 \le \delta_r^2/2.
\end{equation}
Write $\E^*$ for outer expectation. For $\delta_r<1$,
\eqref{eq:router-contrast-entropy} and Cauchy--Schwarz give
\begin{equation}\label{eq:router-local-entropy-integral}
 J(\delta_r,\mathcal F_r,L_2)
 \le C\int_0^{\delta_r}\sqrt{\log(e/u)}\,du
 \le C\delta_r\sqrt{1+\log(e/\delta_r)}.
\end{equation}
Applying \citet[Theorem~2.1]{vandervaart2011local} to
$\mathcal F_r/(1+\beta^2)$ with \eqref{eq:router-local-variance} and
\eqref{eq:router-local-entropy-integral} gives
\begin{equation}\label{eq:router-local-rates}
\begin{aligned}
 \E^*M_n(r)
 &\le C\left\{\frac{J(\delta_r,\mathcal F_r,L_2)}{\sqrt n}
 +\frac{J^2(\delta_r,\mathcal F_r,L_2)}{n\delta_r^2}\right\}\\
 &\le C\left\{\delta_r\sqrt{\frac{\log(e/\delta_r)}{n}}
 +\frac{\log(e/\delta_r)}{n}\right\}.
\end{aligned}
\end{equation}
For $\delta_r\ge1$, \eqref{eq:router-contrast-entropy} gives
$J(1,\mathcal F_r,L_2)\le C$. With envelope $1+\beta^2$,
\citet[Theorem~2.14.1]{vandervaart1996weak} gives $\E^*M_n(r)\le C/\sqrt n$.
For $r\ge\log(en)/n$, we have $\delta_r\ge 1/n$, so
$\log(e/\delta_r)\le\log(en)$ when $\delta_r<1$.
Thus \eqref{eq:router-local-rates} and the bound for $\delta_r\ge1$ give
\begin{equation}\label{eq:normalized-shell-rates}
\begin{aligned}
 \frac{\E^*M_n(r)}{r}
 &\le C\left\{r^{-(2+\alpha)/(2+2\alpha)}\sqrt{\frac{\log(en)}{n}}
       +\frac{\log(en)}{nr}\right\}\\
 &\le 2C r^{-(2+\alpha)/(2+2\alpha)}\sqrt{\frac{\log(en)}{n}},
\end{aligned}
\end{equation}
since $\log(en)/n\le r^{\alpha/(1+\alpha)}$ for $r\le1$ by
$\log(en)/n\le r$, and for $r>1$ by $\log(en)/n\le1$.

\proofstepheading{Uniform control over routers and decisions.}
\leavevmode We now allow an error proportional to the loss. For fixed $c_0>0$, define
\[
 B_n=\sup_{\pi\in\Pi_{\mathfrak X}}\sup_{d\in\mathcal D_\pi}
 \bigl[|(\mathbb P_n-\mathbb P)f_{\pi,d}|-c_0L_\pi(d)\bigr]_+,
 \quad [x]_+=\max\{x,0\}.
\]
By definition, for every $\pi\in\Pi_{\mathfrak X}$ and $d\in\mathcal D_\pi$,
\begin{equation}
\label{eq:full-refit-offset-process}
 |(\mathbb P_n-\mathbb P)f_{\pi,d}|\le c_0L_\pi(d)+B_n.
\end{equation}
Fix $r\ge\log(en)/n$. If $B_n>r$, some $(\pi,d)$ satisfies
$|(\mathbb P_n-\mathbb P)f_{\pi,d}|>c_0L_\pi(d)+r$.
By \eqref{eq:router-local-supremum}, for this pair,
\begin{equation}\label{eq:offset-loss-ranges}
\begin{aligned}
 L_\pi(d)\le r &\implies M_n(r)>r,\\
 2^mr<L_\pi(d)\le 2^{m+1}r
 &\implies M_n(2^{m+1}r)>c_0 2^mr,\quad m\ge0.
\end{aligned}
\end{equation}
Taking a union bound in \eqref{eq:offset-loss-ranges} and applying Markov's
inequality and \eqref{eq:normalized-shell-rates} yields
\begin{equation}\label{eq:offset-tail-limit}
\begin{aligned}
 \Pp^*(B_n>r)
 &\le \frac{\E^*M_n(r)}{r}
 +\sum_{m=0}^\infty\frac{\E^*M_n(2^{m+1}r)}{c_0 2^mr}\\
 &\le C r^{-(2+\alpha)/(2+2\alpha)}\sqrt{\frac{\log(en)}{n}}
 \left(1+\sum_{m=0}^\infty 2^{-m/2}\right),
\end{aligned}
\end{equation}
since $(2+\alpha)/(2+2\alpha)>1/2$.
For any constant $A\ge1$, substituting $r=A\{\log(en)/n\}^{(1+\alpha)/(2+\alpha)}$ in
\eqref{eq:offset-tail-limit} gives
\[
 \Pp^*(B_n>r)\le CA^{-(2+\alpha)/(2+2\alpha)}.
\]
Letting $A\to\infty$ gives
\[
 B_n=O_p\!\left(\{\log(en)/n\}^{(1+\alpha)/(2+\alpha)}\right).
\]

\proofstepheading{Choosing $\widehat t$ for $\widehat p_{\widehat\pi}$.}
Applying \eqref{eq:aligned-score-perturbation} to $\widehat p_{\widehat\pi}$
and \eqref{eq:weighted-boundary-upper} at $r=a_n$ gives
$L_{\widehat\pi}(d_{\widehat\pi,\bar\tau_{\widehat\pi}})\le C a_n^{(1+\alpha)/\nu}$ by \eqref{eq:screening-score-error}.
Since $\beta^2\rho\ge\beta^2\rho_0$, \eqref{eq:regret_id} and
Lemma~\ref{lem:crossfit-uniform} give
\[
\begin{aligned}
 \epsilon_n&:=|\widehat F_\beta(d_{\widehat\pi,\bar\tau_{\widehat\pi}})-V_{\widehat\pi}^\star|\\
 &\le |F_\beta(d_{\widehat\pi,\bar\tau_{\widehat\pi}})-V_{\widehat\pi}^\star|
 +|\widehat F_\beta(d_{\widehat\pi,\bar\tau_{\widehat\pi}})-F_\beta(d_{\widehat\pi,\bar\tau_{\widehat\pi}})|\\
 &\le C a_n^{(1+\alpha)/\nu}+O_p(n^{-1/2}).
\end{aligned}
\]
On $\{\widehat\rho\ge\rho_0/2\}$, for every $t$,
\[
 \widehat F_\beta(d_{\widehat\pi,t})
 =\frac{(1+\beta^2)\mathbb P_n(Yd_{\widehat\pi,t})}
 {\mathbb P_n d_{\widehat\pi,t}+\beta^2\widehat\rho},
 \quad
 \mathbb P_n d_{\widehat\pi,t}+\beta^2\widehat\rho
 \ge\beta^2\rho_0/2>0.
\]
Step~\ref{sec:refit} of ReCal-Route gives
$\widehat F_\beta(d_{\widehat\pi,\widehat t})\ge
\widehat F_\beta(d_{\widehat\pi,\bar\tau_{\widehat\pi}})$.
Multiplying by the respective denominators gives
\begin{equation*}
\begin{aligned}
 (1+\beta^2)\mathbb P_n(Yd_{\widehat\pi,\widehat t})
 &\ge \widehat F_\beta(d_{\widehat\pi,\bar\tau_{\widehat\pi}})
 (\mathbb P_n d_{\widehat\pi,\widehat t}+\beta^2\widehat\rho),\\
 (1+\beta^2)\mathbb P_n(Yd_{\widehat\pi,\bar\tau_{\widehat\pi}})
 &= \widehat F_\beta(d_{\widehat\pi,\bar\tau_{\widehat\pi}})
 (\mathbb P_n d_{\widehat\pi,\bar\tau_{\widehat\pi}}+\beta^2\widehat\rho).
\end{aligned}
\end{equation*}
Subtracting cancels $\beta^2\widehat\rho\,\widehat F_\beta(d_{\widehat\pi,\bar\tau_{\widehat\pi}})$ and gives
\begin{equation}\label{eq:refit-residual-order}
 \mathbb P_n\!\left[\bigl((1+\beta^2)Y-\widehat F_\beta(d_{\widehat\pi,\bar\tau_{\widehat\pi}})\bigr)
 (d_{\widehat\pi,\widehat t}-d_{\widehat\pi,\bar\tau_{\widehat\pi}})\right]\ge0.
\end{equation}
Adding and subtracting $V_{\widehat\pi}^\star$ in \eqref{eq:refit-residual-order}
and using \eqref{eq:oracle-centered-contrast} gives
\begin{equation}\label{eq:cutoff-basic-inequality}
 L_{\widehat\pi}(d_{\widehat\pi,\widehat t})
 \le L_{\widehat\pi}(d_{\widehat\pi,\bar\tau_{\widehat\pi}})
 +|(\mathbb P_n-\mathbb P)(f_{\widehat\pi,d_{\widehat\pi,\widehat t}}-f_{\widehat\pi,d_{\widehat\pi,\bar\tau_{\widehat\pi}}})|
 +\epsilon_n\mathbb P_n|d_{\widehat\pi,\widehat t}-d_{\widehat\pi,\bar\tau_{\widehat\pi}}|.
\end{equation}
Define the class of pairwise disagreements by
\[
 \mathcal H_\Delta
 =\bigl\{\ind\{d\ne d'\}:d,d'\in\mathcal H_\pm\bigr\}.
\]
Since $\mathcal H_\pm$ is VC by \eqref{eq:routed-vc-dimensions},
Sauer's lemma bounds the growth functions by
\[
 \Gamma_{\mathcal H_\Delta}(m)
 \le \Gamma_{\mathcal H_\pm}(m)^2
 \le (m+1)^C.
\]
Thus $\mathcal H_\Delta$ is VC, since $2^m>(m+1)^C$ for large $m$.
With envelope $1$, \citet[Theorems~2.6.7 and~2.14.1]{vandervaart1996weak} give
\[
 \sup_{h\in\mathcal H_\Delta}|(\mathbb P_n-\mathbb P)h|=O_p(n^{-1/2}).
\]
Taking $h=|d_{\widehat\pi,\widehat t}-d_{\widehat\pi,\bar\tau_{\widehat\pi}}|$
and applying the triangle inequality through $d_{\widehat\pi}^\star$
and \eqref{eq:oracle-disagreement} gives
\begin{equation}\label{eq:refit-empirical-disagreement}
\begin{aligned}
 &\mathbb P_n|d_{\widehat\pi,\widehat t}-d_{\widehat\pi,\bar\tau_{\widehat\pi}}|\\
 &\le P(d_{\widehat\pi,\widehat t}\ne d_{\widehat\pi}^\star)+P(d_{\widehat\pi,\bar\tau_{\widehat\pi}}\ne d_{\widehat\pi}^\star)+O_p(n^{-1/2})\\
 &\le C\{L_{\widehat\pi}(d_{\widehat\pi,\widehat t})^{\alpha/(1+\alpha)}+a_n^{\alpha/\nu}\}+O_p(n^{-1/2}).
\end{aligned}
\end{equation}
Apply Young's inequality $C\epsilon_n x^{\alpha/(1+\alpha)}\le x/4+C'\epsilon_n^{1+\alpha}$
at $x=L_{\widehat\pi}(d_{\widehat\pi,\widehat t})$ and $x=a_n^{(1+\alpha)/\nu}$. Since $a_n^{(1+\alpha)/\nu}=o_p(1)$,
\begin{equation}\label{eq:cutoff-remainder-powers}
\begin{aligned}
 \epsilon_n^{1+\alpha}
 &\le Ca_n^{(1+\alpha)^2/\nu}+O_p(n^{-(1+\alpha)/2})
 ,\\
 \epsilon_n O_p(n^{-1/2})
 &\le Ca_n^{(1+\alpha)/\nu}+O_p(n^{-1}).
\end{aligned}
\end{equation}
Multiplying \eqref{eq:refit-empirical-disagreement} by $\epsilon_n$
and using \eqref{eq:cutoff-remainder-powers} with
$\min\{(1+\alpha)/2,1\}>(1+\alpha)/(2+\alpha)$ gives
\begin{equation}\label{eq:cutoff-product}
 \epsilon_n\mathbb P_n|d_{\widehat\pi,\widehat t}-d_{\widehat\pi,\bar\tau_{\widehat\pi}}|
 \le \tfrac14 L_{\widehat\pi}(d_{\widehat\pi,\widehat t})+C a_n^{(1+\alpha)/\nu}+O_p(\{\log(en)/n\}^{(1+\alpha)/(2+\alpha)})
\end{equation}

Applying \eqref{eq:full-refit-offset-process} twice with $c_0=1/4$ gives
\begin{equation}\label{eq:cutoff-offset}
 |(\mathbb P_n-\mathbb P)(f_{\widehat\pi,d_{\widehat\pi,\widehat t}}-f_{\widehat\pi,d_{\widehat\pi,\bar\tau_{\widehat\pi}}})|
 \le\tfrac14\{L_{\widehat\pi}(d_{\widehat\pi,\widehat t})+L_{\widehat\pi}(d_{\widehat\pi,\bar\tau_{\widehat\pi}})\}+2B_n.
\end{equation}
Substituting \eqref{eq:cutoff-product} and \eqref{eq:cutoff-offset}
in \eqref{eq:cutoff-basic-inequality} gives
\[
 L_{\widehat\pi}(d_{\widehat\pi,\widehat t})/2\le Ca_n^{(1+\alpha)/\nu}+O_p(\{\log(en)/n\}^{(1+\alpha)/(2+\alpha)}).
\]
By \eqref{eq:regret_id} and $\mathbb Pd_{\widehat\pi,\widehat t}+\beta^2\rho\ge\beta^2\rho_0$,
\begin{equation}\label{eq:full-refit-within-route-loss}
 V_{\widehat\pi}^\star-F_\beta(\widehat g)
 \le C a_n^{(1+\alpha)/\nu}+O_p(\{\log(en)/n\}^{(1+\alpha)/(2+\alpha)}).
\end{equation}

\proofstepheading{The total rate.}
For $\gamma<1/2$, $2R_n=O_p(n^{-1/2})=o_p(n^{-\gamma})$.
On $\{\widehat\pi\in\Pi_0,\ 2R_n\le c_\Delta n^{-\gamma}/2\}$,
\eqref{eq:active-route-gap-scale} and \eqref{eq:full-refit-screening-gap} imply
\begin{equation}\label{eq:selected-positive-gap}
 \Delta_{\widehat\pi}>0\ \Longrightarrow\
 2R_n\le\tfrac12\Delta_{\widehat\pi}\ \Longrightarrow\
 \Delta_{\widehat\pi}\le 2Ca_n^{(1+\alpha)/\nu}.
\end{equation}
For $\gamma\ge1/2$, \eqref{eq:active-route-gap-scale} gives
$\Delta_{\widehat\pi}\le C_\Delta n^{-\gamma}$ on $\{\widehat\pi\in\Pi_0\}$.
Combining these bounds with \eqref{eq:full-refit-within-route-loss} in
\begin{equation}\label{eq:active-total-decomposition}
 V_n-F_\beta(\widehat g)
 =\Delta_{\widehat\pi}+V_{\widehat\pi}^\star-F_\beta(\widehat g)
\end{equation}
proves \eqref{eq:screening-total-gap-rate}.

\subsection{Proof of Theorem~\ref{thm:strict-recalibration-gain}}
\label{app:proof-strict-recalibration-gain}
\begin{proof}
\leavevmode Fix a router $\pi$. Taking $d=d_\pi^{\rm raw}$ in
\eqref{eq:regret_id} proves \eqref{eq:pop_gain}.
For a score $q$ based on $U_\pi$, let $d=\ind\{q>t\}$.
Suppose $\|q-p_\pi\|_\infty\le a$ and $|t-\tau_\pi|\le h$.
Then
\[
 d\ne d_\pi^\star
 \ \Longrightarrow\ S_\pi\le|q-p_\pi|+|t-\tau_\pi|\le a+h.
\]
If $\rho\ge\rho_0>0$ and $\Pp(0<S_\pi\le u)\le Lu^\alpha$ for
$0<u\le u_0$, with $L>0$ and $\alpha\ge0$, then for $a+h\le u_0$,
\eqref{eq:regret_id} gives
\begin{equation}\label{eq:perturbed-threshold-regret}
\begin{aligned}
 V_\pi^\star-F_\beta(d)
 &=\frac{(1+\beta^2)\mathbb P[S_\pi\ind\{d\ne d_\pi^\star\}]}
         {\mathbb P d+\beta^2\rho}\\
 &\le\frac{(1+\beta^2)(a+h)}{\beta^2\rho_0}\Pp(0<S_\pi\le a+h)\\
 &\le\frac{(1+\beta^2)L}{\beta^2\rho_0}(a+h)^{1+\alpha}.
\end{aligned}
\end{equation}
In Algorithm~\ref{alg:crossfit}, let $\widehat t_{\rm scr}$ denote the cutoff
chosen during routing. Whenever the error bounds hold,
\eqref{eq:perturbed-threshold-regret} applies to
$(q,t)=(\widehat p_\pi^{(-v)},\widehat t_{\rm scr})$ for each fold
and to $(q,t)=(\widehat p_\pi,\widehat t)$ for the full-data fit.

Set $T_n=V_n-F_\beta(\widehat g)=o_p(1)$ by \eqref{eq:screening-total-gap-rate}.
On the cost event in \eqref{eq:crossfit-uniform-event}, both buffered policies
are feasible. By \eqref{eq:raw-routing-population-gap},
\begin{equation}\label{eq:raw-gain-comparison}
 F_\beta(\widehat g)-F_\beta(\widehat g_{\rm raw})
 \ge (V_n-T_n)-(V_n-\Delta^{\rm raw})=\Delta^{\rm raw}-T_n .
\end{equation}
By \eqref{eq:raw-gain-comparison}, the gain is at least $\Delta_0/2$ except
on an event of probability at most
$\delta_n+\Pp(\Delta^{\rm raw}<\Delta_0)+\Pp(T_n>\Delta_0/2)=o(1)$.
\end{proof}

\section{Implementation Details}
\label{app:implementation}

\Needspace{14\baselineskip}
\subsection[Plan library and realized costs]{Plan library and realized costs}

Table~\ref{tab:plans} summarizes the three types of call plans.
With $J$ judges, there are $J$ singleton plans and $J(J-1)$ ordered
pairs for each of the two cascades.

\begin{table}[H]
\caption{Executable plan families; $y_j$ is judge $j$'s hard output.}
\label{tab:plans}
\centering
\small
\begin{tabularx}{\linewidth}{@{}lXX@{}}
\toprule
Plan & Second call & Raw decision \\
\midrule
Singleton $j$ & Never & $y_j$ \\
Recovery $j\vee k$ & If $y_j=0$ & $y_j\lor y_k$ \\
Confirmation $j\wedge k$ & If $y_j=1$ & $y_j\land y_k$ \\
\bottomrule
\end{tabularx}
\end{table}

Let $c_{\mathrm{ctx}}$ denote the cost of acquiring the context
and $c_j$ the cost of calling judge $j$. The realized costs are
\[
\begin{aligned}
 C_j&=c_{\mathrm{ctx}}+c_j,\\
 C_{j\vee k}
 &=c_{\mathrm{ctx}}+c_j+\ind\{y_j=0\}c_k,\\
 C_{j\wedge k}
 &=c_{\mathrm{ctx}}+c_j+\ind\{y_j=1\}c_k.
\end{aligned}
\]
For the six judges M1, M2, M3, M4, M5, and V235, the costs per
1,000 items are $0.100$, $0.100$, $1.431$, $5.675$, $5.901$, and $0.100$
units, respectively. We use the context costs in Section~\ref{sec:experiments}.

\subsection[Implementation of ReCal-Route]{Implementation of ReCal-Route}

\subsubsection[Candidate partition directions]{Candidate partition directions}
\label{app:partition-directions}

To find the partition that Algorithm \ref{alg:crossfit} uses for MILP optimization, we project the (featurized) context on $\xi(z)=u^\top\varphi(z)$, where $\varphi$ is the feature map as explained in Section~\ref{sec:setting}. In our experiments, we simply use $\varphi(z)=z$.

We first limit the dimensionality of the context. Because the tag context is has only $6$ binary values, we can use the context feature $\varphi(z)$ directly. On the other hand, the CLIP embeddings has $768$ dimensions ($2\times 768$ for multimodal settings) so we have to perform dimensionality reduction onto $16$ directions. 

Then, we choose candidate directions that makes the scalar scores $\xi(z)$ either (i) predictive of the human label $Y_{i}$, or (ii) indicative of the differences in the collection of judge correctnesses. To that end, for the first direction, we fit a ridge-penalized logistic regression of
$Y_i$ on the context variables, choosing the inverse regularization $C=1$. As for exposing the differences in judge correctness, we denote
$R_{ij}=\ind\{y_{ij}=Y_i\}$ as the indicator of whether judge $j$ is correct.
Let $Z_c$ of dimension $n\times d$ (context of dimension $d$) and $R_c$ of dimension $n\times J$ be the centered context and correctness matrices.
We compute the fitted values $\widehat R_{c}:=Z_{c}\widehat\Omega$ from an OLS of $R_{c}$ on $Z_{c}$. Then, we perform PCA on $\widehat R_{c}$ and obtain the first three right singular vectors $v_{Rh}$. The candidate direction are thus the nonzero
coefficient vectors $\widehat\Omega v_{Rh}$, as multiplying these on the left by $Z_{c}$ gives the dimension-reduced matrix of $\widehat R_{c}$. We use
$u_h=\widehat\Omega v_{Rh}$ directly for tags context and 
$u_h=\widehat L\widehat\Omega v_{Rh}$ for CLIP embeddings.

\subsubsection[Quantile partitions]{Quantile partitions}\label{app:quant_partitions}
To ensure that each group has enough support, we sort the scalar scores $\xi(Z_{i})$ and partition them using $K-1$ quantile thresholds. Mathematically, for each candidate score $\xi$, let $\widehat b_q$ be the empirical
$q/K$ quantile of the training scores, $q=1,\ldots,K-1$. We assign item
$i$ to cell
\[
 k_i=1+\sum_{q=1}^{K-1}\ind\{\xi(Z_i)>\widehat b_q\}.
\]
The candidate directions (and resulting cutpoints) are optimized on the training set. We avoid optimizing the cutpoints as well due to possible support collapse and overfitting. Each resulting partition is fixed during cross-fitted recalibration and MILP optimization, and chosen based on best development $F_{1}$, subject to budget constraints. The chosen partition is then evaluated on the test set.

\subsubsection[Cross-fitting for conditional probability estimates]{Cross-fitting for conditional probability estimates}
\label{app:crossfit-evidence}

We fit a separate recalibration model for each call plan (e.g. a single judge or a pair of judges). To narrow down the number of regressions, we assume for two-judge call plans that conditional on the context $Z$, the particular judges, and their evidence (namely outputs and confidence scores), the distribution of $Y$ does not depend on the order in which the judges are called.

Let $\widetilde z_i$ be the preprocessed context (e.g. for embeddings we do a dimensionality reduction/standard scaling first so strictly it is not $z_{i}$). For item $i$, we denote its' covariates for a generic single judge plan $\{j\}$ and a two-judge plan $\{r, t\}$ as
\begin{equation}
\label{eq:state-design}
\begin{aligned}
 W_{i,\{j\}}
   &= \bigl(\{j\},\widetilde z_i,y_{ij},q_{ij}\bigr),\\
 W_{i,\{r,t\}}
   &= \bigl(\{r,t\},\widetilde z_i,y_{ir},q_{ir},y_{it},q_{it}\bigr),
   \quad r<t.
\end{aligned}
\end{equation}
For two-judge plans, we censor the other judges' output and evidence by setting them to $0$, because they are not actually called in inference mode. For instance with a call plan $a=j\wedge k$, $\Phi_a$ in Step~\ref{sec:pipeline_ovr}
selects the coefficient block for $\{j\}$ or $\{j,k\}$ according to
the judges called and sets the other block to zero.

We fit these recalibration models using five-fold cross-fitting with approximately equal-sized folds. For each held-out fold, we fit
PCA and standardize the numerical predictors using only the other four
folds. We then use all training observations to refit one recalibration model, as in line 16 of Algorithm \ref{alg:crossfit}. As a technical detail, we do not scale predictors whose standard deviation is too small, and the same folds are used to fit competing recalibration models, i.e. logistic and ridge regression.

The recalibration models only incorporate main effects, and we do not penalize the intercept. This means that there are $8$ predictors for singleton plans and $10$ predictors for the two-judge plans regarding tag context; these numbers are $130$ and $132$ for embedding context correspondingly. The regularization penalty grid is prespecified to be $\Lambda=\{10^{-1+6r/7}:r=0,\ldots,7\}$.

\Needspace{10\baselineskip}
\subsubsection[Joint optimization of routing and decision threshold]{Joint optimization of routing and decision threshold}

With eight cells and 20 plans, the MILP in \eqref{eq:assignment}
has $8\times20=160$ binary assignment variables. We solve it using
\texttt{scipy.optimize.linprog} with \texttt{method='highs'}, integer
variables, and bounds $[0,1]$. We update the retained assignment and
its corresponding input $\phi$ only when the cross-fitted $F_1$ strictly
increases. We use an absolute tolerance of $10^{-9}$ and at most 80
iterations. The implementation is in
\texttt{vlm\_judge\_policies/\_helpers/recalib\_core.py}.
Table~\ref{tab:hyperparameters} summarizes the experimental settings.

\begin{table}[H]
\caption{Experimental settings for VLM safety screening.}
\label{tab:hyperparameters}
\centering
\footnotesize
\setlength{\tabcolsep}{3pt}
\begin{tabularx}{\linewidth}{@{}lX@{}}
\toprule
Component & VLM \\
\midrule
Outer protocol & 40 stratified 70/30 splits \\
Selected plans & 20 \\
Routing class & $K=8$; one logistic + three RRR directions \\
Recalibration folds & Five folds with fold-specific PCA and scaling \\
Recalibration candidates & Eight penalties per family; additive \\
Context dimensions & Tags 6; CLIP routing 16 / recalibration 128 \\
Selection & Per-budget cross-fitted $F_1$ \\
Joint optimization & At most 80 iterations; tolerance $10^{-9}$ \\
Budgets & $5.25,5.5,5.75,6$ \\
\bottomrule
\end{tabularx}
\end{table}

\subsection[Tuning of competing methods]{Tuning of competing methods}\label{subsec:tuning}
We tune the competing methods on our data using cross-fitting (of the entire procedure) on five folds of the same train-test data split to select the best hyperparameters. For hyperparameter configurations that achieve the same OOF accuracy, we tie-break using lower cost. First, for RouterBench-kNN, we vary the neighborhood size $k\in \{5, 10, 40\}$ and a willingness-to-pay parameter over a grid. For Avengers-Pro, we first cluster the items into $60$ clusters using K-means during training; we match a new test item in inference mode to the four nearest centroids to select the call plan with the best score, which is a linearized objective of quality and cost. Here we tune the weight $\alpha$ of this objective over $\{0, 0.05, \cdots, 1\}$. For Unified Router, we fit a logistic regression with inverse regularization $C=1$ and vary
the cost penalty parameter over a grid. Lastly, for the WISERouter method, we consider number of clusters in $\{8, 12, 16, 20\}$.

\FloatBarrier

\section[Additional experimental results]{Additional experimental results}
\label{app:plan-count-results}

We further describe the setup of our experiment in Section \ref{sec:experiments}, where we design the space of possible call plans so that to get better predictive power such as $F_{1}$, in a rough sense, we have to choose call plans with higher cost. To this end, we apply each plan $a$ to all training
items to calculate sample $\widehat F_{1}$, and retain only plans with $\widehat F_1(a)<b\widehat C(a)$, where $\widehat C(a)$ includes early stopping and context cost
($0.1$ for tags, zero for CLIP). We note that recalibration is not used in our design, where we maintain that $\widehat F_{1}$ refers strictly to the plans' own outputs. We set $b$ such that exactly 20 judges are selected, and use only the training data in our design so as not to invite leakage. The same $20$ plans are kept throughout the settings and budgets considered.

We now describe how we use recalibration on top of other competing methods. We reuse the set of possible recalibration models from our method for the competing methods as well. Throughout we fix the existing procedure of the competing methods, possibly optimized over hyperparameter grids like in Subsection \ref{subsec:tuning}. We choose the recalibration model simply from cross-fitting using OOF accuracy. Then, we estimate $\widehat{p}:=\mathbb{P}(Y_{i}=1|W_{i})$ on all training data, and select the optimal threshold $\widehat t$ for the final decision by training accuracy (which may be different between these methods). For the results in Tables~\ref{tab:twenty-tags} and~\ref{tab:twenty-clip}, we average only over data splits where the procedure successfully returns a procedure. As WISERouter is a stochastic method, we run it five times per split using different random seeds and count a split as successful only if all five runs succeed, in which case
we average $F_1$ and cost over the five runs.

The results show that in $22/24$ combinations of setting and budget, ReCal-Route returns a successful procedure, and where it fails to do so all the other methods also fail to return a successful procedure ($B=5.25$, both tags and embeddings). Our method improves
upon the best such competitor by $3.82$--$29.03$ pp.
WISERouter finds a feasible policy on most splits only for multimodal
inputs with tags at $B\ge5.75$ or with CLIP at $B=6$. In all other settings
and budgets, it succeeds on at most 14 of 40 splits. Therefore, its reported mean $F_1$ over
successful splits may suffer from selection bias where such splits may be "easier" to return a procedure.

\begin{table}[H]
\centering
\caption{VLM results with 20 call plans and 6 content tags. We report mean held-out $F_1$
(\%) before and after post-call recalibration, mean realized cost per 1,000 items and
the number $n$ of successful splits out of 40. ReCal-Route uses $F_1$ for model
and cutoff selection.}
\label{tab:twenty-tags}
\footnotesize
\setlength{\tabcolsep}{2pt}
\begin{tabular*}{\linewidth}{@{\extracolsep{\fill}}l*{3}{rrrr}@{}}
\toprule
& \multicolumn{4}{c}{Render-only} & \multicolumn{4}{c}{Render--mesh grid} &
\multicolumn{4}{c}{Multimodal} \\
\cmidrule(lr){2-5}\cmidrule(lr){6-9}\cmidrule(l){10-13}
Method & Before & After & Cost & $n$ & Before & After & Cost & $n$ & Before & After & Cost & $n$ \\
\midrule
\multicolumn{13}{@{}l}{\textit{Budget $B=5.25$}} \\
ReCal-Route & -- & 84.26 & 4.967 & 40 & -- & 83.91 & 5.140 & 40 & -- & 72.75 & 5.247 & 10 \\
RouterBench-kNN & 47.47 & 79.78 & 4.882 & 40 & 48.53 & 80.14 & 4.775 & 40 & 60.92 & 65.96 & 5.181 & 10 \\
Avengers-Pro & 55.23 & 80.09 & 5.123 & 40 & 58.39 & 79.92 & 5.144 & 40 & 62.42 & 66.29 & 5.237 & 10 \\
Unified Router & 45.40 & 79.86 & 4.720 & 40 & 47.18 & 80.30 & 4.684 & 40 & 61.25 & 66.07 & 5.184 & 10 \\
WISERouter & -- & -- & -- & 0 & -- & -- & -- & 0 & -- & -- & -- & 0 \\
\midrule
\multicolumn{13}{@{}l}{\textit{Budget $B=5.5$}} \\
ReCal-Route & -- & 83.83 & 5.219 & 40 & -- & 84.18 & 5.312 & 40 & -- & 77.38 & 5.477 & 40 \\
RouterBench-kNN & 57.41 & 79.75 & 5.302 & 40 & 63.26 & 80.43 & 5.307 & 40 & 61.72 & 71.17 & 5.481 & 35 \\
Avengers-Pro & 61.07 & 80.27 & 5.369 & 40 & 66.01 & 79.52 & 5.413 & 40 & 67.38 & 70.61 & 5.483 & 39 \\
Unified Router & 59.40 & 79.79 & 5.265 & 40 & 66.11 & 80.21 & 5.327 & 40 & 67.48 & 68.39 & 5.465 & 39 \\
WISERouter & -- & -- & -- & 0 & -- & -- & -- & 0 & 67.50 & 66.25 & 5.475 & 2 \\
\midrule
\multicolumn{13}{@{}l}{\textit{Budget $B=5.75$}} \\
ReCal-Route & -- & 83.89 & 5.256 & 40 & -- & 84.02 & 5.504 & 40 & -- & 77.69 & 5.653 & 40 \\
RouterBench-kNN & 58.12 & 79.80 & 5.450 & 40 & 62.46 & 80.55 & 5.426 & 40 & 66.39 & 68.01 & 5.633 & 40 \\
Avengers-Pro & 64.43 & 81.31 & 5.651 & 40 & 69.67 & 81.01 & 5.642 & 40 & 69.98 & 71.45 & 5.669 & 40 \\
Unified Router & 63.62 & 81.75 & 5.598 & 40 & 69.07 & 81.78 & 5.517 & 40 & 68.82 & 67.63 & 5.511 & 40 \\
WISERouter & 68.65 & 82.81 & 5.692 & 1 & 77.79 & 81.63 & 5.717 & 1 & 68.56 & 67.83 & 5.555 & 33 \\
\midrule
\multicolumn{13}{@{}l}{\textit{Budget $B=6$}} \\
ReCal-Route & -- & 83.90 & 5.261 & 40 & -- & 84.05 & 5.572 & 40 & -- & 77.46 & 5.737 & 40 \\
RouterBench-kNN & 59.98 & 80.13 & 5.570 & 40 & 66.72 & 81.10 & 5.695 & 40 & 66.90 & 68.40 & 5.696 & 40 \\
Avengers-Pro & 65.39 & 81.59 & 5.837 & 40 & 71.79 & 82.49 & 5.875 & 40 & 70.20 & 72.30 & 5.781 & 40 \\
Unified Router & 65.51 & 81.69 & 5.667 & 40 & 71.90 & 82.03 & 5.629 & 40 & 68.81 & 67.68 & 5.512 & 40 \\
WISERouter & 69.70 & -- & 6.007 & 6 & 77.02 & -- & 5.957 & 14 & 68.34 & -- & 5.595 & 40 \\
WISERouter ($+R_{\rm acc}$) & -- & 81.13 & 5.962 & 3 & -- & 82.46 & 5.949 & 12 & -- & 67.81 & 5.595 & 40 \\
\bottomrule
\end{tabular*}
\end{table}

\clearpage
\begin{table}[H]
\centering
\caption{VLM results with 20 call plans and CLIP embeddings. We report mean held-out $F_1$
(\%) before and after post-call recalibration, mean realized cost per 1,000 items and
the number $n$ of successful splits out of 40. ReCal-Route uses $F_1$ for model
and cutoff selection.}
\label{tab:twenty-clip}
\footnotesize
\setlength{\tabcolsep}{2pt}
\begin{tabular*}{\linewidth}{@{\extracolsep{\fill}}l*{3}{rrrr}@{}}
\toprule
& \multicolumn{4}{c}{Render-only} & \multicolumn{4}{c}{Render--mesh grid} &
\multicolumn{4}{c}{Multimodal} \\
\cmidrule(lr){2-5}\cmidrule(lr){6-9}\cmidrule(l){10-13}
Method & Before & After & Cost & $n$ & Before & After & Cost & $n$ & Before & After & Cost & $n$ \\
\midrule
\multicolumn{13}{@{}l}{\textit{Budget $B=5.25$}} \\
ReCal-Route & -- & 85.47 & 4.954 & 40 & -- & 84.94 & 5.081 & 40 & -- & 75.75 & 5.241 & 9 \\
RouterBench-kNN & 57.50 & 84.67 & 5.192 & 40 & 63.12 & 85.36 & 5.198 & 40 & 62.50 & 74.86 & 5.108 & 9 \\
Avengers-Pro & 61.56 & 84.36 & 5.208 & 40 & 65.44 & 85.42 & 5.181 & 40 & 68.12 & 73.91 & 5.235 & 9 \\
Unified Router & 56.64 & 85.00 & 5.232 & 40 & 62.77 & 84.98 & 5.237 & 40 & 61.30 & 73.94 & 5.098 & 9 \\
WISERouter & -- & -- & -- & 0 & -- & -- & -- & 0 & -- & -- & -- & 0 \\
\midrule
\multicolumn{13}{@{}l}{\textit{Budget $B=5.5$}} \\
ReCal-Route & -- & 85.60 & 4.983 & 40 & -- & 85.12 & 5.219 & 40 & -- & 77.08 & 5.482 & 40 \\
RouterBench-kNN & 61.69 & 84.75 & 5.411 & 40 & 67.01 & 85.40 & 5.401 & 40 & 71.58 & 75.80 & 5.452 & 40 \\
Avengers-Pro & 66.30 & 84.63 & 5.426 & 40 & 72.74 & 84.84 & 5.456 & 40 & 70.04 & 73.82 & 5.438 & 40 \\
Unified Router & 61.65 & 85.40 & 5.546 & 40 & 68.27 & 85.52 & 5.537 & 40 & 68.66 & 77.18 & 5.464 & 40 \\
WISERouter & -- & -- & -- & 0 & -- & -- & -- & 0 & -- & -- & -- & 0 \\
\midrule
\multicolumn{13}{@{}l}{\textit{Budget $B=5.75$}} \\
ReCal-Route & -- & 85.57 & 5.002 & 40 & -- & 85.07 & 5.264 & 40 & -- & 77.07 & 5.684 & 40 \\
RouterBench-kNN & 63.45 & 84.39 & 5.497 & 40 & 70.07 & 85.19 & 5.568 & 40 & 73.25 & 74.91 & 5.626 & 40 \\
Avengers-Pro & 69.01 & 85.15 & 5.672 & 40 & 74.17 & 85.44 & 5.658 & 40 & 70.50 & 73.83 & 5.634 & 40 \\
Unified Router & 65.03 & 85.17 & 5.829 & 40 & 70.92 & 85.16 & 5.796 & 40 & 71.87 & 77.57 & 5.607 & 40 \\
WISERouter & 69.72 & -- & 5.762 & 2 & 74.06 & -- & 5.779 & 1 & 71.12 & -- & 5.698 & 1 \\
WISERouter ($+R_{\rm acc}$) & -- & 87.12 & 5.745 & 1 & -- & 88.99 & 5.779 & 1 & -- & 75.10 & 5.698 & 1 \\
\midrule
\multicolumn{13}{@{}l}{\textit{Budget $B=6$}} \\
ReCal-Route & -- & 85.61 & 5.016 & 40 & -- & 85.14 & 5.311 & 40 & -- & 77.33 & 5.877 & 40 \\
RouterBench-kNN & 67.89 & 84.67 & 5.823 & 40 & 73.42 & 85.64 & 5.791 & 40 & 73.25 & 74.91 & 5.626 & 40 \\
Avengers-Pro & 71.03 & 84.98 & 5.950 & 40 & 75.08 & 85.55 & 5.893 & 40 & 70.59 & 73.90 & 5.772 & 40 \\
Unified Router & 67.08 & 85.31 & 5.974 & 40 & 71.88 & 85.53 & 5.880 & 40 & 71.87 & 77.57 & 5.607 & 40 \\
WISERouter & 70.62 & -- & 6.000 & 8 & 78.42 & -- & 5.940 & 1 & 69.34 & -- & 5.873 & 31 \\
WISERouter ($+R_{\rm acc}$) & -- & 85.90 & 6.002 & 7 & -- & 85.61 & 5.940 & 1 & -- & 74.46 & 5.868 & 27 \\
\bottomrule
\end{tabular*}
\end{table}

After competitor recalibration, ReCal-Route still performs the best in all
40-split comparisons with tags and with CLIP on render-only inputs.
With CLIP on the render--mesh grid at $B=6$, we lose $0.50$ pp to RouterBench-kNN
but spend $8.3\%$ less ($5.311$ versus $5.791$). With multimodal CLIP inputs, recalibrated
Unified Router has both higher $F_1$ and lower cost at the three largest budgets.

\end{document}